\documentclass[]{fairmeta}

\usepackage{wrapfig}
\usepackage{tabularx}
\usepackage{textcomp}
\usepackage{stfloats}
\usepackage{url}
\usepackage{verbatim}
\usepackage{titlesec}
\usepackage{tocloft}
\usepackage{adjustbox}
\usepackage{multirow}
\usepackage{pifont}
\usepackage{tikz}
\usepackage{comment}
\usepackage{amsmath,amssymb} 
\usepackage{colortbl}  
\usepackage{color}
\usepackage{booktabs} 
\usepackage{hyperref}
\usepackage{graphicx}    
\usepackage{subcaption} 
\usepackage{multirow} 
\usepackage{booktabs} 
\usepackage{subcaption} 
\RequirePackage{xspace}
\makeatletter
\DeclareRobustCommand\onedot{\futurelet\@let@token\@onedot}
\def\@onedot{\ifx\@let@token.\else.\null\fi\xspace}

\makeatother

\definecolor{adptorange}{RGB}{248, 205, 172}
\definecolor{cmpblue}{RGB}{189, 215, 238}
\definecolor{cmpblue}{RGB}{189, 215, 238}

\definecolor{our_red}{RGB}{232,157,160}
\definecolor{our_blue}{RGB}{136,206,230}
\definecolor{our_orange}{RGB}{246,200,168}
\definecolor{our_green}{RGB}{178,211,164}

\definecolor{attn_code0}{RGB}{247,215,200}
\definecolor{attn_code1}{RGB}{238,169,139}
\definecolor{mlp_code0}{RGB}{204,201,221}
\definecolor{mlp_code1}{RGB}{102,95,153}

\definecolor{token_blue}{RGB}{84, 120, 140}

\usepackage{pifont}       
\usepackage{bbding}       
\usepackage{fontawesome}
\usepackage{xspace}

\usepackage{float}

\newlength\savewidth

\newcolumntype{x}[1]{>{\centering\arraybackslash}p{#1pt}}
\newcolumntype{y}[1]{>{\raggedright\arraybackslash}p{#1pt}}
\newcolumntype{z}[1]{>{\raggedleft\arraybackslash}p{#1pt}}

\renewcommand{\paragraph}[1]{\vspace{1mm}\noindent\textbf{#1}}
\usepackage{colortbl}
\usepackage{xcolor}
\usepackage{wrapfig}

\renewcommand{\paragraph}[1]{\vspace{1.25mm}\noindent\textbf{#1}}

\usepackage{listings}

\usepackage{amsmath,amsfonts,bm}

\def\1{\bm{1}}

\DeclareMathAlphabet{\mathsfit}{\encodingdefault}{\sfdefault}{m}{sl}
\SetMathAlphabet{\mathsfit}{bold}{\encodingdefault}{\sfdefault}{bx}{n}

\usepackage[T1]{fontenc}
\usepackage{amssymb}
\usepackage{booktabs}
\usepackage{array}
\usepackage{multirow}
\usepackage{graphicx}
\usepackage{hyperref}
\usepackage{url}
\usepackage{amsthm}
\usepackage{enumitem}
\usepackage{wrapfig}
\usepackage{tabularx}
\usepackage{array}
\usepackage{booktabs}

\usepackage[table]{xcolor}
\definecolor{rowgray}{gray}{0.92}
 \usepackage[ruled,vlined,linesnumbered]{algorithm2e}
\usepackage{graphicx} 
\usepackage{caption} 
\AtBeginDocument{%
  \setlength{\dbltextfloatsep}{8pt plus 0pt minus 2pt}
  \setlength{\belowcaptionskip}{0pt}
  \setlength{\abovecaptionskip}{5pt}%
  \setlength{\floatsep}{10pt plus 2pt minus 2pt}%
  \setlength{\textfloatsep}{12pt plus 2pt minus 4pt}%
  \setlength{\intextsep}{10pt plus 2pt minus 2pt}%
}

\definecolor{codeblue}{rgb}{0.25, 0.5, 0.5}
\definecolor{codekw}{rgb}{0.35, 0.35, 0.75}
\lstdefinestyle{Pytorch}{
    language = Python,
    backgroundcolor = \color{white},
    basicstyle = \fontsize{9pt}{8pt}\selectfont\ttfamily\bfseries,
    columns = fullflexible,
    aboveskip=1pt,
    belowskip=1pt,
    breaklines = true,
    captionpos = b,
    commentstyle = \color{codeblue},
    keywordstyle = \color{codekw},
}

\definecolor{green}{HTML}{009000}
\definecolor{red}{HTML}{ea4335}

\title{Cross-modal Heterogeneous Privileged Policy Optimization for Medical Image Understanding}

\author[1,2*]{Juntao Jiang}
\author[2,3,1*]{Wenqi Zhong}
\author[2,3,1*]{Guangyu Guo}
\author[2]{Yiming Huang}
\author[2,4]{Zhenyu Yi}
\author[2,3]{Jianwei Xu}
\author[1]{Muxuan Gao}
\author[5]{Xiaobin Hu}
\author[2]{Ling Zhang}
\author[1]{Yong Liu}
\author[1\dagger]{Jiangning Zhang}
\author[2,3,1\dagger]{Zhongwei Qiu}
\affiliation[1]{Zhejiang University}
\affiliation[2]{DAMO Academy, Alibaba Group\\}
\affiliation[3]{Hupan Lab}
\affiliation[4]{Shanghai Jiaotong University}
\affiliation[5]{National University of Singapore}
\contribution[*]{Equal contribution}
\contribution[\dagger]{Corresponding author}

\abstract{
Foundation models for medical imaging now span self-supervised vision, dense supervision, and vision--language learning, offering complementary knowledge about structure, localization, and semantics. Clinical deployment, however, still favors compact vision-only models, and transferring from such heterogeneous teachers jointly is difficult because their modalities, objectives, and representation spaces do not match. We introduce HiPPO, an on-policy distillation framework that transfers heterogeneous multimodal foundation models into a compact vision-only student. Conditioned on the current student state, HiPPO samples candidate representations as binary selections over a unified codebook, scores each in the native space of every applicable teacher via teacher-specific projectors and compatibility functions, and reinforces candidates with stronger group-relative feedback. The selected representations drive position-wise visual distillation from frozen visual foundation models and privileged semantic distillation from a frozen medical vision--language model conditioned on annotation-derived views available only during training. We further establish MedBridge-Bench, spanning case-level disease diagnosis and voxel-level lesion recognition over more than 18{,}000 volumetric CT, MRI, and
PET/CT studies. Across these settings, HiPPO improves compact medical vision models and
attains competitive performance, while all teachers,
privileged inputs, and policy modules are discarded at inference.
}

\date{\today}

\usepackage{xspace}
\newcommand{\method}{HiPPO\xspace}
\newcommand{\methodlong}{Cross-modal Heterogeneous Privileged Policy Optimization\xspace}

\newcommand{\benchmark}{MedBridge-Bench\xspace}

\begin{document}
\thispagestyle{firstheader}
\maketitle
\pagestyle{empty}

\section{Introduction}

Medical image understanding is rapidly entering the foundation-model era. Recent advances span self-supervised visual encoders~\citep{oquab2024dinov2,simeoni2025dinov3,perez2025exploring}, vision--language models (VLMs)~\citep{zhang2023biomedclip}, promptable segmentation models~\citep{kirillov2023segment,MedSAM,zhu2024medical}, and medical vision--language models~\citep{xu2025lingshu,jiang2025hulu}. Trained with different architectures, objectives, modalities, and supervision signals, these models acquire complementary knowledge of anatomical structure and texture, boundary and localization cues, cross-modal semantic alignment, and diagnostic semantics. Collectively, they offer a rich but fragmented source of supervision for medical image understanding.

Despite their growing capabilities, directly deploying foundation models is often impractical due to clinical computation, privacy, and input constraints, as illustrated in Fig.~\ref{fig:deploy}. The central challenge is therefore to transfer this heterogeneous knowledge from  diverse teachers within a unified framework while retaining a compact, vision-only student at inference. While knowledge distillation offers a natural solution~\citep{hinton2015distilling}, jointly absorbing heterogeneous knowledge is difficult: teachers differ fundamentally in dimensionality, granularity, and representation space, making static weighting or fixed projections suboptimal. Furthermore, distillation utility varies with the student's evolving state and spatial context. Effective transfer must therefore dynamically adapt not only to what each teacher provides, but to what the student currently needs and can absorb. 

A policy-based perspective naturally suits this setting: rather than committing to fixed teacher architectures, it learns which representations best serve the student's current state, allowing supervision to evolve on-policy with the learner~\citep{ross2011reduction,agarwal2024policy,gu2024minillm}. However, existing methods target autoregressive students with discrete token actions and response-level alignment. In contrast, language-free medical vision students produce continuous, spatially structured representations for dense prediction, lacking natural token spaces or rollouts. Extending on-policy distillation to heterogeneous multimodal teachers therefore requires a representation-level action space, a mechanism to convert incomparable teacher outputs into feedback, and an objective that filters weak or conflicting candidates.

We address these challenges with \textbf{\methodlong (\method)}, framing heterogeneous multimodal knowledge transfer as student-conditioned policy optimization. Conditioned on the student state, a policy samples representations as binary selections over a unified codebook. These candidates are projected into each teacher's native space, evaluated via compatibility functions, and updated using group-relative advantages, avoiding forcing teachers into a single target space. The selected representations guide position-wise visual distillation from frozen visual foundation models and privileged semantic distillation from a medical vision--language model conditioned on training-only lesion-centered views~\citep{pechyony2010theory,lopez2015unifying}. At inference, all auxiliary modules, teachers, and privileged inputs are discarded, leaving only the vision student. We further introduce~\textbf{\benchmark}, spanning 19 public datasets and three independent out-of-distribution cohorts (>18{,}000 volumetric CT, MRI, and PET/CT studies) to evaluate lesion detection and segmentation across modalities and distribution shifts. \method improves compact medical vision models across both in-distribution and out-of-distribution settings. Our contributions are threefold:

\begin{figure*}[!tp]
  \centering
  \includegraphics[width=\linewidth]{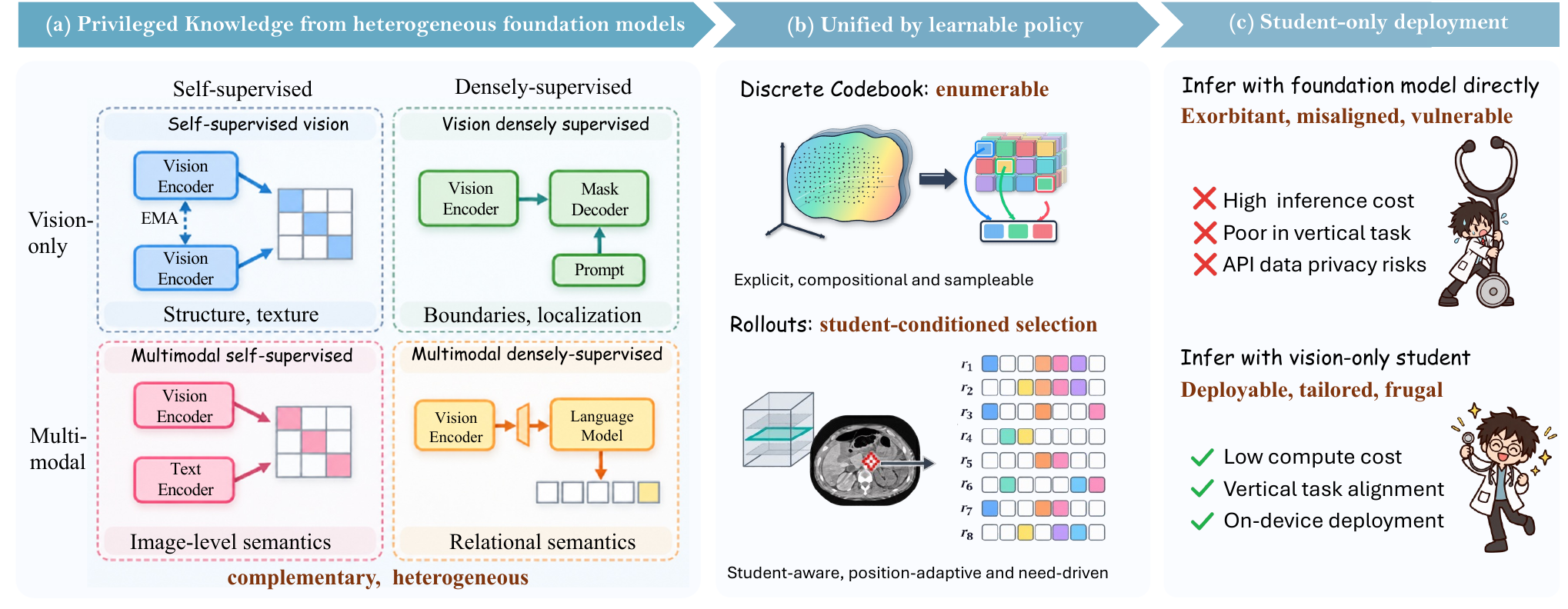}
   \caption{\textbf{Motivation of the cross-modal  heterogeneous privileged distillation.} (a) Heterogeneous foundation models provide complementary privileged knowledge; (b) A discrete codebook makes their composition enumerable, dynamic rollouts make the composition adaptive; (c) Vision-only student is deployed, avoiding the cost, mismatch for domain and tasks, and potential privacy risk.}
  \vspace{-3mm}
  \label{fig:deploy}
\end{figure*}


\begin{itemize}[leftmargin=1.46em, labelsep=0.5em, itemsep=3pt, topsep=3pt,parsep=0pt]
    \item We formulate knowledge transfer from heterogeneous multimodal foundation models to a
    language-free medical vision student as a student-conditioned on-policy learning problem,
    where actions compose candidate representations from a shared codebook rather than select
    teachers.
    \item We propose \method, which converts teacher-specific feedback into group-relative
    advantages for adaptive representation sampling and combines position-wise visual distillation
    with training-only privileged semantic supervision.
    \item We establish \benchmark, covering 19 public datasets, three independent
    out-of-distribution cohorts, and more than 18{,}000 volumetric studies, and demonstrate gains in
    case-level lesion detection and voxel-level lesion segmentation across diverse evaluation
    settings.
\end{itemize}

\section{Related Work}

\subsection{Medical Foundation Models}

Foundation models encode prior knowledge at a scale that no single task-specific medical cohort can provide, and they span several complementary families. In 2D, biomedical vision--language models such as BiomedCLIP~\citep{zhang2023biomedclip} align large collections of image--text pairs in a shared embedding space, which yields cross-modal representations that transfer to unseen pathologies. General self-supervised backbones such as DINOv2~\citep{oquab2024dinov2} and DINOv3~\citep{simeoni2025dinov3} instead learn semantically rich visual features without text supervision, and recent evidence indicates that such vision-only pretraining can match or exceed vision--language pretraining on downstream segmentation~\citep{perez2025exploring}. Promptable segmentation models, including the SAM series~\citep{kirillov2023segment,ravi2025sam,carion2026sam} and their medical adaptations~\citep{MedSAM,ma2025medsam2,zhu2024medical,liu2025medsam3}, supply a different form of prior knowledge: dense feature maps and refined masks that carry localization and boundary information across diverse anatomies and imaging conditions. In 3D, self-supervised methods such as VoCo~\citep{wu2024voco} and UniMiSS+~\citep{xie2024unimiss+}, together with transfer from automatically annotated abdominal CT~\citep{li2024well}, capture inter-slice relationships and organ topology that independently processed 2D images cannot represent completely. Volumetric vision--language backbones~\citep{blankemeier2026merlin,bai2024m3d,wu2025towards} and report-generation systems~\citep{hamamci2024ct2rep,bassi2025radgpt} instead associate volumes with clinical language. At a broader semantic level, medical multimodal LLMs~\citep{li2023llava,xu2025lingshu,jiang2025hulu,yuan2026clinfusion} add diagnostic semantics that are difficult to recover from dense visual features alone. Taken together, these families provide complementary but non-commensurate forms of supervision, and their architectures, objectives, spatial resolutions and representation spaces differ substantially, making direct feature matching or fixed aggregation inadequate in general. We therefore treat them as a heterogeneous pool of frozen teachers rather than as interchangeable backbone alternatives.

\subsection{On-Policy Distillation}

On-policy distillation trains a student on outputs induced by its own evolving policy, with teacher feedback evaluated on those outputs rather than exclusively on teacher-generated data. Querying the teacher along learner-induced trajectories reduces compounding error from quadratic to linear growth in the sequence horizon~\citep{ross2011reduction}, and modern language-model distillation accordingly matches teacher and student predictive distributions along student-generated sequences~\citep{kim2016sequence,lin2020autoregressive,agarwal2024policy,gu2024minillm,ko2024distillm}. Group-relative policy objectives remove the separately trained value model by normalizing the rewards of multiple sampled outputs against their group statistics~\citep{shao2024deepseekmath,yang2025qwen3,zhao2026opod}. The principle has recently been extended to vision--language students: VOLD~\citep{bousselham2026vold} distills reasoning knowledge along visual-question rollouts, Visual-Advantage OPD~\citep{liu2026visual} concentrates supervision on vision-dependent tokens through a teacher-derived visual advantage, Med-OPD~\citep{qian2026med} uses ground-truth answer hints as privileged signals to steer the teacher toward clinically relevant tokens, and CA-OPD~\citep{li2026opd} applies a strict-to-relaxed correction schedule to structured visual prediction. A parallel line constructs the teacher--student asymmetry between two views of a single model, using magnified crops~\citep{yuan2026vision}, degraded student inputs~\citep{li2026self}, or a modality-balance trust region~\citep{bi2026opd}.

These methods largely instantiate on-policy learning in an autoregressive output space, where actions are tokens and targets are question-answering, reasoning or structured-prediction outputs rather than dense spatial representations. A language-free dense visual predictor has neither a vocabulary-valued action space nor a text decoder on which token-level feedback can be imposed, and heterogeneous visual teachers produce representations with different dimensions, spatial resolutions and semantic geometries. Extending the on-policy principle to this setting therefore requires (i)~a representation-level action space, (ii)~a mechanism for constructing student-conditioned candidate representations, and (iii)~teacher-specific compatibility functions that can evaluate those candidates without forcing all teachers into a common representation space. \method addresses this gap by treating codebook compositions as student-conditioned latent candidates and evaluating each candidate against the applicable dense targets in the native space of each teacher.

\subsection{Privileged Information Distillation}

Learning using privileged information (LUPI) considers a teacher that has access during training to side information unavailable to the deployed student~\citep{vapnik2009new,vapnik2015learning}, an asymmetry that naturally connects to knowledge distillation, where privileged information can improve the teacher's target or representation without changing the student's inference-time inputs~\citep{lopez2015unifying,pechyony2010theory}. In computer vision, privilege has taken the form of high-resolution images for efficient super-resolution~\citep{lee2020learning}, future frames for online action detection~\citep{zhao2022progressive}, and longitudinal screening histories for mammography risk prediction~\citep{karimian2026longitudinal}. In medical imaging, anatomy-privileged distillation uses organ and tumor masks available only during training to guide a teacher's token routing over 3D MRI volumes, and distills that routing knowledge into a mask-free student~\citep{go2026anatomy}. Privileged supervision is complementary to on-policy distillation, and several multimodal OPD methods already condition teacher supervision on information unavailable to the deployed student, such as an answer hint~\citep{qian2026med} or a magnified evidence view~\citep{yuan2026vision}. These nevertheless remain text-decoder VLMs whose rollouts are autoregressive token sequences. Anatomy-privileged distillation, in turn, transfers a fixed routing target rather than evaluating student-conditioned sampled representations.

In \method, privileged information and on-policy learning enter through two complementary branches. Frozen visual teachers evaluate student-conditioned, per-position latent rollouts constructed from non-privileged image views; separately, a frozen medical VLM observes an annotation-derived lesion-centered view and provides a differentiable semantic target, without participating in the per-position rollout reward. The same language-free volumetric student therefore benefits from two distinct training-only asymmetries: adaptive teacher feedback on its own sampled latent representations, and semantic supervision derived from information unavailable at deployment. To our knowledge, prior work has not combined representation-level on-policy transfer from heterogeneous dense visual teachers with a privileged semantic distillation branch in a compact, language-free visual predictor.

\subsection{Multi-teacher Distillation}

Multi-teacher knowledge distillation consolidates complementary knowledge from multiple pretrained models into a single student, and existing approaches differ primarily in what is adapted and how heterogeneous knowledge is aggregated. One line adjusts teacher contributions: AMTML-KD~\citep{liu2020adaptive} learns instance-specific mixtures of teacher soft targets while transferring grouped intermediate hints, MTED~\citep{wang2023mted} introduces pixel-wise teacher weighting for semantic segmentation, and MTKD-RL~\citep{yang2025multi} learns sample-wise weights from teacher--student discrepancies and loss-based feedback. A complementary line broadens the capabilities of a shared encoder. AM-RADIO~\citep{ranzinger2024radio} uses teacher-specific projection heads, Theia~\citep{shang2024theia} employs feature translators for robot learning, UNIC~\citep{sariyildiz2024unic} combines a ladder of intermediate-layer projectors with loss-guided teacher dropping, EUPE~\citep{zhu2026efficient} separates aggregation from compression through a large proxy teacher, and DUNE~\citep{sariyildiz2025dune} incorporates 3D scene knowledge with cross-patch interaction. Medical applications have likewise explored adaptive multi-teacher distillation under limited data~\citep{loussaief2025adaptive} and foundation-model-based frameworks~\citep{liu2026adaptive}. These approaches adapt the contribution of teacher-specific supervision rather than defining actions that construct local representation candidates, and they are evaluated in image-based rather than volumetric medical settings. Jointly addressing 2D-to-3D medical transfer, local representation-composition decisions, spatially prioritized distillation, multi-task volumetric prediction, and training-only privileged semantics therefore remains underexplored.

\section{Method: HiPPO}\label{sec:method}

\begin{figure*}[!t]
    \centering
    \includegraphics[width=\textwidth]{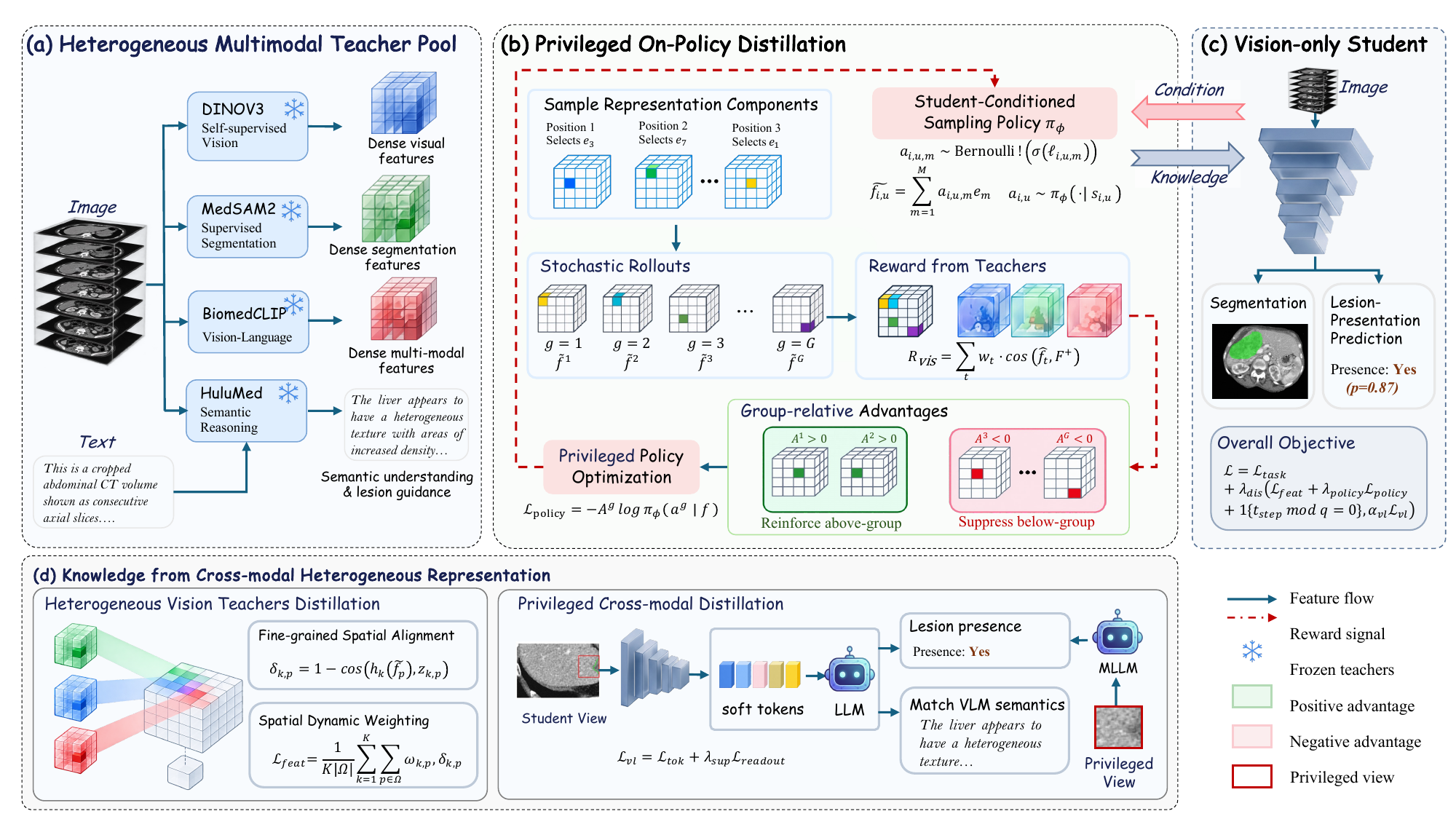}
    \caption{\textbf{Overview of \method.} Frozen heterogeneous teachers give complementary feedback for advantage-guided rollout learning. A student-conditioned policy samples candidate rollouts from a unified representation codebook and scores them against the frozen visual teachers; above-group rollouts are reinforced, and the same rewards, normalized across positions, weight where visual features are distilled. A frozen medical VLM adds privileged semantic supervision via soft tokens, all distilled into one compact multi-task medical vision student.
}
    \label{fig:method_overview}
\end{figure*}

\subsection{Problem Setup and Overview}\label{sec:overview}

\textbf{Task formulation.}
Let $x\in\mathbb{R}^{C\times H_1\times H_2\times H_3} \in \mathcal{D}$ be a 3D medical image. A compact vision student $S_\theta=H_\theta\circ E_\theta$ encodes $f=E_\theta(x)$ and predicts $\hat y=H_\theta(f)$. We consider a heterogeneous multimodal teacher set indexed by $\mathcal{J}=\{1,\dots,K\}\cup\{\mathrm{vl}\}$:
\begin{equation}
\mathcal{T}=\{T_{j,\phi_j^*}\}_{j\in\mathcal{J}}=\mathcal{T}_{\mathrm{vis}}\cup\{T_{\mathrm{vl},\phi_{\mathrm{vl}}^*}\},
\quad \mathcal{T}_{\mathrm{vis}}=\{T_{k,\phi_k^*}\}_{k=1}^{K},
\quad z_{j}=T_{j,\phi_j^*}\!\left(v_j(x)\right)\in\mathcal{Z}_j,
\label{eq:heterogeneous_teachers}
\end{equation}
where $\phi_j^*$ denotes frozen teacher parameters. These teachers are heterogeneous in modality, architecture, and representation. Input adapters $v_j$ map the 3D volume to each teacher's input space, while learnable projectors $h_{\psi_j}: f \mapsto \mathcal{Z}_j$ align student features with the corresponding teacher representations. The two teacher groups provide asymmetric supervisory signals. Specifically, visual teachers $\mathcal{T}_{\mathrm{vis}}$ score sampled student rollouts via dense targets from $h_{\psi_k}$, and the VLM $T_{\mathrm{vl}}$ supplies a distribution-level semantic target conditioned on projected student tokens (Sec.~\ref{sec:feat}).

\textbf{Framework overview.}
As shown in Fig.~\ref{fig:method_overview}, we define the \emph{Medical Vision On-Policy Distillation} framework to train a compact student via a student-conditioned rollout policy under frozen foundation model supervision, and instantiate it as \textbf{\method (\methodlong)}. Specifically, we first encode the input medical image into local student states to condition the rollout policy. The sample candidate representations from a unified codebook and score them using compatibility rewards from frozen visual teachers. Next, we compute group-relative advantages from these rewards to scale the policy gradient, and normalize them across spatial positions to dictate \emph{where} dense features are distilled. Finally, we leverage a frozen medical VLM to supply token-level probability distributions for privileged semantic distillation. For the architecture, the student comprises a shared 3D encoder, dense segmentation decoders, and a multi-label presence head. The teacher pool includes three heterogeneous frozen visual models (DINOv3~\citep{simeoni2025dinov3}, BiomedCLIP~\citep{zhang2023biomedclip}, MedSAM2~\citep{ma2025medsam2}) and one frozen medical VLM (HuluMed~\citep{jiang2025hulu}); implementation details are deferred to App.~\ref{app:student_teacher}.

\textbf{Training and inference.}
We train the overall framework by optimizing a complete objective that combines foundational task supervision with two distillation branches and the rollout term supplying their priorities. Specifically, we first define the task loss by applying a joint Dice and cross-entropy loss to the dense segmentation targets alongside a binary cross-entropy loss for multi-label presence prediction, yielding $\mathcal{L}_{\mathrm{task}}=\mathcal{L}_{\mathrm{dense}}+\lambda_{\mathrm{cls}}\,\mathcal{L}_{\mathrm{cls}}$, where $\mathcal{L}_{\mathrm{dense}}$ aggregates the per-target segmentation terms. We then construct the total training objective as: 
\begin{equation}
\mathcal{L}
=\mathcal{L}_{\mathrm{task}}
+\lambda_{\mathrm{dis}}\!\left(
\mathcal{L}_{\mathrm{feat}}
+\lambda_{\mathrm{policy}}\mathcal{L}_{\mathrm{policy}}
+\mathbf{1}\{t_{\mathrm{step}}\bmod q=0\}\,
\alpha_{\mathrm{vl}}\mathcal{L}_{\mathrm{vl}}\right),
\label{eq:total_loss}
\end{equation}
where $t_{\mathrm{step}}$ is the optimization step and the semantic term is evaluated only every $q$ steps to reduce the computational overhead of the frozen VLM. We detail the gradient flow and the stop-gradient mechanism applied during this periodic evaluation in App.~\ref{app:optimization_details}. During inference, we discard all teacher components, auxiliary projectors, and the rollout machinery. \textbf{We retain solely the compact medical vision student ($E_\theta$, its dense decoders, and the presence head), ensuring the deployment cost remains identical to standard supervised baselines.}

\subsection{Student-Conditioned Rollout Policy}\label{sec:rollout_policy}
For on-policy exploration across heterogeneous teacher spaces, we assemble candidate representations via discrete codebook selection rather than continuous regression. Specifically, we first condition a unified codebook on the evolving local student states to generate base representations, and then draw multiple stochastic rollouts per spatial position to construct a diverse candidate pool for immediate teacher evaluation.

\textbf{Unified rollout codebook.}
We define a decision unit $u\in\mathcal{U}_i$ as a specific spatial index on the student's 3D bottleneck feature. We extract the student's underlying feature vector $f_{i,u}$ and apply a lightweight projection to construct the local state $s_{i,u}=\varphi(f_{i,u})$. This state construction only depends on the student parameter evolving $s_{i,u}$ without depend on teacher or supervision cues. To generate the candidate representation for position $u$, we utilize a unified codebook $\mathcal{E}=\{e_m\}_{m=1}^{M}$ as a discrete basis. Specifically, we predict Bernoulli logits $\ell_{i,u}$ over the codebook components via the policy network and sample binary actions to assemble the final feature:
\begin{equation}
a_{i,u,m}\sim\operatorname{Bernoulli}\!\left(\sigma(\ell_{i,u,m})\right),
\qquad
\tilde f_{i,u}=\sum_{m=1}^{M}a_{i,u,m}e_m,
\qquad
a_{i,u}\sim\pi_\phi(\cdot\mid s_{i,u}).
\label{eq:on_policy_sampling}
\end{equation}
This sampled action directly constructs a candidate student representation at position $u$, driven by the projected student state $s_{i,u}$.

\textbf{Multiple rollout candidates.}
For each decision unit $u$, we draw $G$ independent stochastic actions from the policy $\pi_\phi(\cdot\mid s_{i,u})$ to produce $G$ candidate representations $\{\tilde f_{i,u}^{(g)}\}_{g=1}^{G}$, termed \emph{rollouts}. Each rollout is an on-policy representation constructed solely from the projected student state $s_{i,u}$ and evaluated immediately via teacher feedback. Since each action vector activates distinct codebook components, these $G$ rollouts provide diverse representation hypotheses for the same spatial position.

\subsection{Advantage-Guided Rollout Learning}\label{sec:adv_rollout}
To reinforce candidate representations that align with heterogeneous visual teachers, we compute group-relative advantages from compatibility rewards and utilize them to scale the policy gradients.

\textbf{Visual teacher rewards.}
Let $\emptyset\neq\mathcal{K}_{i,u}\subseteq\{1,\dots,K\}$ index the visual teachers providing valid guidance for decision unit $u$. We map each rollout representation $\tilde f_{i,u}^{(g)}$ via a teacher-specific projector $h_k$ and evaluate it against the teacher target $z_{k,i,u}$ using a compatibility function $q_k$, yielding the rollout reward:
\begin{equation}
r_{i,u}^{(g)}=\frac{1}{|\mathcal{K}_{i,u}|}
\sum_{k\in\mathcal{K}_{i,u}}
q_k\!\left(h_k(\tilde f_{i,u}^{(g)}),z_{k,i,u}\right),
\label{eq:teacher_reward}
\end{equation}
where $q_k$ denotes the cosine agreement defined in Eq.~\ref{eq:feat_distance}. Since a view-level scalar cannot guide dense spatial rollouts, we exclude the medical VLM from this reward. We therefore reformulate its supervision as a differentiable distributional target (Eq.~\ref{eq:sem_loss}). Agreement is therefore evaluated exclusively on representations, as frozen encoders provide no mask-level references. We apply this identical reward formulation to derive the policy advantage by normalizing across rollouts within a position, and to determine the distillation difficulty in Sec.~\ref{sec:feat} by normalizing across positions within a batch.


\textbf{Group-relative advantage.}
Given $G$ candidate rollouts for the same state $s_{i,u}$, we compute the group-relative advantage~\citep{shao2024deepseekmath}:
\begin{equation}
A_{i,u}^{(g)}=
(r_{i,u}^{(g)}-\bar r_{i,u})/
{(\sqrt{G^{-1}\sum_{g'=1}^{G}\left(r_{i,u}^{(g')}-\bar r_{i,u}\right)^2}+\epsilon)},
\qquad
\bar r_{i,u}=\frac{1}{G}\sum_{g=1}^{G}r_{i,u}^{(g)},
\label{eq:representation_advantage}
\end{equation}
where $\epsilon>0$ ensures numerical stability. This advantage quantifies whether a specific rollout achieves above- or below-group visual-teacher consistency conditioned strictly on the projected student state $s_{i,u}$.

\textbf{Policy optimization.}
We optimize the policy by minimizing a joint objective that combines a differentiable alignment loss, a group-relative policy gradient, and an entropy regularization term:
\begin{equation}
\mathcal{L}_{\mathrm{policy}}=\frac{1}{|\mathcal{K}|\,G}\sum_{k\in\mathcal{K}}\sum_{g=1}^{G}
\Big[1-q_k\!\big(h_k(\tilde f^{(g)}),z_k\big)\Big]
-\frac{1}{G}\sum_{g=1}^{G}\operatorname{sg}\!\left(A^{(g)}\right)
\log\pi_\phi\!\left(a^{(g)}\mid s\right)
-\beta\,\mathcal{H}\!\left[\pi_\phi(\cdot\mid s)\right],
\label{eq:policy_loss}
\end{equation}
where $\operatorname{sg}(\cdot)$ blocks gradient flow through the advantage, $\beta$ controls the entropy bonus to prevent action collapse, and $\mathcal{K}=\mathcal{K}_{i,u}$ denotes the valid-teacher set from Eq.~\ref{eq:teacher_reward} (subscripts omitted for brevity). Since the sampled codebook composition enters the advantage strictly as a detached scalar, the alignment term provides the sole differentiable path shaping the codebook representations, while the policy gradient exclusively governs discrete component selection.

\subsection{Prioritized Visual Distillation}\label{sec:feat}

\textbf{2.5D-to-3D alignment.}
Each visual teacher processes pseudo-RGB axial views constructed from neighboring slices. We extract its 2D token grids in-plane at the bottleneck positions and aggregate them within student depth bins to form aligned targets $z_{k,p}\in\mathbb{R}^{C_k}$ for spatial positions $p\in\Omega$. A projector $h_k$ maps the deterministic student representation $f_p$ into the feature space of teacher $k$. We measure their agreement and the induced distance as:
\begin{equation}
q_k(u,v)=\cos(u,v),
\qquad
\delta_{k,p}=1-q_k\!\left(h_k(f_p),\,z_{k,p}\right).
\label{eq:feat_distance}
\end{equation}
The distance metric $\delta_{k,p}$ directly distills the deterministic student representation $f_p$. The sampled rollouts influence this alignment objective exclusively through the per-position weighting defined below. App.~\ref{app:feature_details} details the view construction and axial aggregation.

\textbf{Prioritized weights.}
We define the per-position distillation weight using three detached criteria. First, the alignment-difficulty criterion reuses the rollout reward from Eq.~\ref{eq:teacher_reward}, normalizing it across spatial positions rather than across rollouts:
\begin{equation}
\bar q_{k,p}=\frac{1}{G}\sum_{g=1}^{G}
q_k\!\left(h_k(\tilde f_p^{(g)}),z_{k,p}\right), \qquad D_{k,p}=\Big[\,t-\mathrm{clip}\big(\tfrac{\bar q_{k,p}-\mu_k}{\sigma_k+\epsilon},-b,b\big)\Big]_+,
\label{eq:difficulty}
\end{equation}
where $\mu_k$ and $\sigma_k$ denote the batch mean and standard deviation of $\bar q_{k,\cdot}$ over $\Omega$, $t$ specifies the target agreement level, and $b$ bounds the influence of batch outliers. Second, the in-plane transition salience exploits the axes resolved independently by the teachers:
\begin{equation}
\bar G_p=\frac{1}{2C}\sum_{c=1}^{C}\!\left(|\Delta_h f_c|_p+|\Delta_w f_c|_p\right),
\qquad
G_p=\frac{\bar G_p-\min_{q\in\Omega_n}\bar G_q}{\max_{q\in\Omega_n}\bar G_q-\min_{q\in\Omega_n}\bar G_q+\epsilon}\in[0,1],
\label{eq:salience}
\end{equation}
where $\Delta_h$ and $\Delta_w$ compute forward differences under replicate padding. Third, the segmentation-error criterion flags currently misclassified bottleneck positions via $\eta_p=\mathbf{1}\{\hat y_p\neq y_p\}$, evaluated against the training label (App.~\ref{app:feature_details}). We combine these three criteria using an element-wise maximum and normalize the result to unit mean:

\begin{equation}
u_{k,p}=\max\left(G_p,\;D_{k,p},\;\eta_p\right), \quad \omega_{k,p}=\frac{u_{k,p}}{|\Omega|^{-1}\sum_{q\in\Omega}u_{k,q}+\epsilon}, \quad \mathcal{L}_{\mathrm{feat}}=\frac{1}{|\mathcal{K}|\,|\Omega|}
\sum_{k\in\mathcal{K}}\sum_{p\in\Omega}\omega_{k,p}\,\delta_{k,p}.
\label{eq:feat_loss}
\end{equation}
Here, $D_{k,p}$ upweights positions where rollouts lag behind the teacher relative to the batch, while $G_p$ and $\eta_p$ retain structurally salient or misclassified regions. The hinge operation prevents well-aligned positions from gaining emphasis. App.~\ref{app:feature_details} provides the derivation, tail-risk interpretation, and visualizations of the realized weights (Fig.~\ref{fig:prio_stats}).

\textbf{Privileged semantic matching.}
Dense visual teachers supply spatial targets but lack diagnostic semantics. We therefore introduce a frozen medical VLM supervised under privileged information~\citep{pechyony2010theory,lopez2015unifying}. Specifically, the annotation defines a magnified lesion-centered view visible exclusively to the teacher. A trainable projection $\Psi$ maps the student's bottleneck features into $N_s$ soft tokens within the VLM's embedding space. We condition the VLM jointly on these tokens and the student's own crop, grounding the student-side distribution in the student's current representation rather than in the privileged view. The diagnostic semantics themselves are supplied by the frozen VLM and distilled into the encoder through this matching. This semantic path remains entirely disjoint from the rollout codebook (Sec.~\ref{sec:rollout_policy}) since it involves neither discrete actions nor RL rewards, relying solely on a differentiable divergence. Let $P_\tau$ and $Q_\tau$ denote the teacher and student-conditioned distributions at generated position $\tau$. We restrict both distributions to the teacher's Top-$K_{\mathrm{tok}}$ tokens and renormalize them. The token-matching term aligns these restricted distributions via Jensen--Shannon divergence. Simultaneously, the readout term queries the conditioned VLM using per-class yes/no prompts under view-level labels to anchor the token alignment to the clinical annotation:
\begin{equation}
\mathcal{L}_{\mathrm{vl}}=\mathcal{L}_{\mathrm{tok}}+\lambda_{\mathrm{sup}}\mathcal{L}_{\mathrm{readout}}=T^{-1}\textstyle\sum_{\tau}\mathrm{JSD}\!\left(\tilde P_\tau\,\|\,\tilde Q_\tau\right)+\lambda_{\mathrm{sup}}\,\mathrm{BCE}\!\left(\hat{\mathbf{c}}_{\mathrm{VLM}},\mathbf{c}\right).
\label{eq:sem_loss}
\end{equation}
Here $\tilde P_\tau$ and $\tilde Q_\tau$ denote $P_\tau$ and $Q_\tau$ restricted to the teacher's Top-$K_{\mathrm{tok}}$ support and renormalized over that set. We use this restriction because the JSD remains bounded when teacher-preferred tokens still carry little student mass. Unlike the freely learned presence head, the readout forces view-level semantics into the frozen VLM's space. App.~\ref{app:semantic_details} details view construction, lesion-free handling and the Top-$K_{\mathrm{tok}}$ restriction.

\section{Experiment}


\begin{table*}[t]
\centering
\
\caption{Lesion-level classification and segmentation results on the internal test set of MedBridge-CT.TumorExt.\{organ\}. Models in the \textit{w/ LLMs} group were fine-tuned on the training set as in~\citet{bassi2025radgpt}; BAcc is balanced accuracy and AUC the area under the receiver-operating-characteristic curve. 
Best results are highlighted in \textbf{bold} and runners-up \underline{underlined}.}
\label{tab:lesion_detection}

\setlength{\tabcolsep}{2pt}

\renewcommand{\arraystretch}{0.94}
\fontsize{6.3}{7.7}\selectfont  
\hspace*{-\tabcolsep}%
\begin{tabular}{l *{12}{c} *{4}{c}}

\toprule
\multirow{2}{*}{\textbf{Model}} & \multicolumn{4}{c}{\textbf{Liver Tumor (\%)}} & \multicolumn{4}{c}{\textbf{Kidney Tumor(\%)}} & \multicolumn{4}{c}{\textbf{Pancreas Tumor(\%)}} & \multirow{2}{*}{\textbf{BAcc}} & \multirow{2}{*}{\textbf{AUC}} & \multirow{2}{*}{\textbf{F1}} & \multirow{2}{*}{\textbf{Dice}}\\
\cmidrule(lr){2-5}\cmidrule(lr){6-9}\cmidrule(lr){10-13}
 & \textbf{BAcc} & \textbf{AUC} & \textbf{F1} & \textbf{Dice} & \textbf{BAcc} & \textbf{AUC} & \textbf{F1} & \textbf{Dice} & \textbf{BAcc} & \textbf{AUC} & \textbf{F1} & \textbf{Dice} & & & & \\
\midrule
\multicolumn{17}{@{}l}{\textit{w/o LLMs}}\\
\midrule
nnU-Net~\citep{isensee2021nnu} & 77.10 & 82.66 & 49.14 & 44.41 & 69.68 & 73.27 & 50.99 & 43.55 & 51.23 & 45.02 & 21.65 & 17.45 & 66.00 & 66.98 & 40.60 & 35.14 \\

SwinUNETR~\citep{hatamizadeh2021swin} & 82.29 & 85.71 & 56.19 & 53.67 & 74.76 & 77.21 & 57.89 & 55.63 & 64.86 & 68.67 & 29.57 & 24.75 & 73.97 & 77.20 & 47.89 & 44.68 \\
3D UX-Net~\citep{lee20223d} & 83.09 & 85.47 & 53.76 & 55.90 & 75.49 & 77.25 & 58.19 & 58.92 & 66.90 & 69.38 & 33.25 & 25.56 & 75.16 & 77.37 & 48.40 & 46.79 \\

CLIP-driven~\citep{liu2023clip} & 82.75 & 86.39 & 55.26 & 47.21 & 75.41 & 77.92 & 57.84 & 52.38 & 62.90 & 65.93 & 29.01 & 21.75 & 73.69 & 76.75 & 47.37 & 40.45 \\
TransUNet~\citep{chen2024transunet} & 75.58 & 76.35 & 52.83 & 31.02 & 68.03 & 68.84 & 51.55 & 23.52 & 55.41 & 55.05 & 21.69 & 3.05 & 66.34 & 66.75 & 42.02 & 19.20 \\

UniMiSS+~\citep{xie2024unimiss+} & \underline{84.97} & 85.18 & \textbf{58.73} & 58.42 & \underline{78.45} & 77.72 & 61.77 & \textbf{62.44} & 76.25 & \underline{79.25} & \underline{47.92} & 24.50 & \underline{79.89} & \underline{80.72} & \underline{56.14} & 48.45 \\

U-Mamba~\citep{ma2024u} & 79.33 & 84.74 & 50.47 & 53.58 & 75.89 & 77.28 & 57.95 & 56.44 & 61.78 & 64.76 & 27.96 & 23.88 & 72.33 & 75.59 & 45.46 & 44.63 \\

SuPreM~\citep{li2024well} & 83.77 & \underline{86.50} & 56.04 & \underline{58.57} & 78.36 & \underline{79.83} & 63.06 & \underline{61.48} & 71.57 & 75.12 & 37.35 & \underline{29.05} & 77.90 & 80.48 & 52.15 & \underline{49.70} \\
GF-Screen~\citep{wu2026glance} & 73.26 & 73.77 & 54.69 & 28.67 & 74.90 & 75.32 & \underline{63.10} & 40.18 & 63.15 & 63.05 & 40.54 & 11.72 & 70.44 & 70.71 & 52.78 & 26.86 \\
\midrule
\multicolumn{17}{@{}l}{\textit{w/ LLMs}}\\
\midrule
CT2Rep~\citep{hamamci2024ct2rep} & 56.74 & -- & 26.70 & -- & 54.08 & -- & 32.21 & -- & 46.25 & -- & 0.00 & -- & 52.36 & -- & 19.64 & -- \\

M3D~\citep{bai2024m3d} & 43.47 & -- & 14.11 & -- & 33.68 & -- & 10.51 & -- & 32.57 & -- & 5.87 & -- & 36.57 & -- & 10.16 & -- \\
RadFM~\citep{wu2025towards} & 49.56 & -- & 7.02 & -- & 50.38 & -- & 7.91 & -- & 49.94 & -- & 0.00 & -- & 49.96 & -- & 4.98 & -- \\

RadGPT~\citep{bassi2025radgpt} & 67.57 & -- & 33.74 & -- & 62.21 & -- & 31.92 & -- & \textbf{85.46} & -- & 44.80 & -- & 71.75 & -- & 36.82 & -- \\
CT-Chat~\citep{hamamci2026generalist} & 49.54 & -- & 6.36 & -- & 53.03 & -- & 29.48 & -- & 58.40 & -- & 25.08 & -- & 53.65 & -- & 20.31 & -- \\

Merlin~\citep{blankemeier2026merlin} & 66.06 & -- & 44.97 & -- & 61.45 & -- & 40.32 & -- & 59.52 & -- & 26.51 & -- & 62.34 & -- & 37.27 & -- \\
\midrule
\textbf{\method (ours)} & \textbf{85.11} & \textbf{91.67} & \underline{57.01} & \textbf{61.20} & \textbf{82.28} & \textbf{89.80} & \textbf{68.86} & 60.38 & \underline{83.23} & \textbf{89.53} & \textbf{58.00} & \textbf{35.64} & \textbf{83.54} & \textbf{90.33} & \textbf{61.29} & \textbf{52.41} \\
\bottomrule
\end{tabular}
\end{table*}

\begin{figure*}[!t]
\centering
\includegraphics[width=\textwidth]{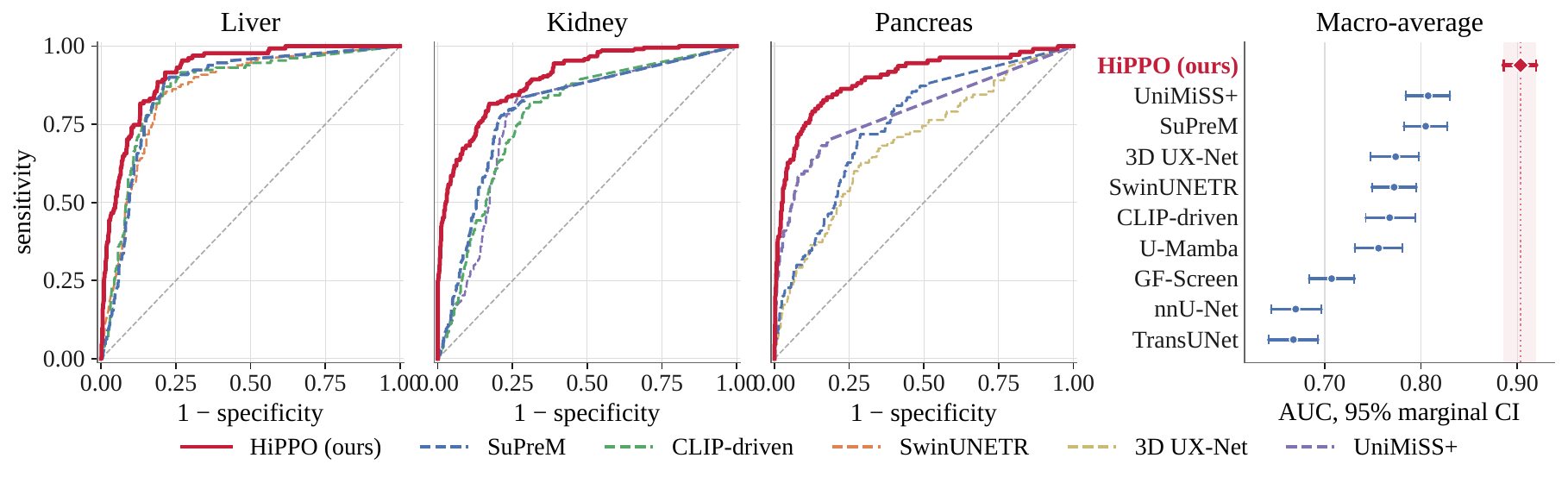}
\caption{Lesion-level ROC curves per organ and macro-averaged AUC
with each model's own 95\% case-level bootstrap confidence interval (CI) on the internal
test set of MedBridge-CT.TumorExt. All nine baseline intervals are disjoint from \method's at the macro level.}
\label{fig:roc_macro_ci}
\end{figure*}

\begin{table*}[t]
    \centering
    \setlength{\tabcolsep}{6.2pt}       
    \renewcommand{\arraystretch}{0.94}   
    \fontsize{6.3}{7.7}\selectfont 
    \caption{Lesion classification and segmentation performance on the out-of-distribution test set of MedBridge-CT.TumorExt.\{organ\}.
    Best results are shown in \textbf{bold} and runners-up \underline{underlined}.}
    \label{tab:external_cohorts}

    \hspace*{-\tabcolsep}%
\begin{tabular}{l cccc ccc  cccc} 
    \toprule
    \multirow{2}{*}{\textbf{Model}}
    & \multicolumn{4}{c}{\textbf{Liver Tumor (\%)}}
    & \multicolumn{3}{c}{\textbf{Kidney Tumor (\%)}}
    & \multicolumn{4}{c}{\textbf{Pancreas Tumor (\%)}}\\
    \cmidrule(lr){2-5}\cmidrule(lr){6-8}\cmidrule(lr){9-12}
    & \textbf{BAcc} & \textbf{AUC} & \textbf{F1} & \textbf{Dice}
    & \textbf{BAcc} & \textbf{AUC} & \textbf{F1}
    & \textbf{BAcc} & \textbf{AUC} & \textbf{F1} & \textbf{Dice} \\
    \midrule
    nnU-Net~\citep{isensee2021nnu}
        & 67.43 & 77.01 & 64.84 & 28.62
        & 67.35 & 75.84 & 78.58
        & 51.84 & 48.03 & 40.27 & 18.83 \\
    
    SwinUNETR~\citep{hatamizadeh2021swin}
        & 68.70 & 81.75 & 61.77 & 27.26
        & 81.29 & 87.91 & 82.68
        & 63.59 & 67.95 & 45.95 & 23.14 \\
    3D UX-Net~\citep{lee20223d}
        & \underline{74.17} & \underline{86.21} & \underline{73.80} & \underline{39.06}
        & 83.69 & 88.71 & 84.49
        & 66.41 & \underline{72.03} & 49.48 & 25.47 \\
    
    CLIP-driven~\citep{liu2023clip}
        & 61.26 & 64.07 & 62.08 & 10.43
        & 68.55 & 81.04 & 79.35
        & 52.07 & 51.31 & 35.74 & ~4.28 \\
    TransUNet~\citep{chen2024transunet}
        & 65.58 & 66.00 & 52.85 & 12.46
        & 76.82 & 78.97 & 75.15
        & 54.88 & 57.50 & 24.22 & ~4.27 \\
    
    UniMiSS+~\citep{xie2024unimiss+}
        & 72.70 & 80.86 & 70.47 & 29.18
        & 88.44 & 88.87 & \underline{89.49}
        & \underline{69.60} & 71.58 & \underline{54.60} & 21.45 \\
            U-Mamba~\citep{ma2024u}
        & 64.67 & 82.85 & 50.89 & 32.92
        & \underline{88.67} & \underline{90.78} & 89.42
        & 61.22 & 71.39 & 37.94 & 22.79 \\
    
    SuPreM~\citep{li2024well}
        & 72.63 & 82.61 & 70.87 & 30.33
        & 80.94 & 90.24 & 79.52
        & 66.07 & 70.49 & 49.03 & \underline{26.45} \\
    GF-Screen~\citep{wu2026glance}
        & 64.82 & 64.64 & 46.53 & 11.29
        & 84.08 & 84.66 & 82.00
        & 59.32 & 59.60 & 31.86 & ~8.05 \\
    \midrule
    \textbf{\method{} (ours)}
        & \textbf{84.66} & \textbf{91.82} & \textbf{89.90} & \textbf{46.80}
        & \textbf{90.56} & \textbf{93.22} & \textbf{91.11}
        & \textbf{77.56} & \textbf{86.50} & \textbf{67.04} & \textbf{31.68} \\
    \bottomrule
    \end{tabular}
\end{table*}

\subsection{Benchmark: MedBridge-Bench}\label{sec:benchmark}

We construct \textit{MedBridge-Bench} from public and private datasets~\citep{akin2016tcga_kirc,linehan2016tcga_kich,blankemeier2026merlin, hernandez_petzsche_2022_7960856, gatidis_2024_6gjsg-zcg93,bartnik2024waw,jackson_2025_15281784, peeters_2025_14223624,luo2025primary,bassi2025radgpt,wu2026glance, li2026pants}, comprising 20{,}752 scored instances drawn from 18{,}658 unique volumetric studies across CT, MRI, and PET/CT. The benchmark is organized into five sub-benchmarks:
\textit{MedBridge-CT.TumorExt} is a CT tumor dataset with an internal, in-distribution (IID) test set and external, out-of-distribution (OOD) cohorts, enabling assessment of generalization under distribution shift.
\textit{MedBridge-CT.TumorInt} is a second CT tumor dataset with internal evaluation only.
\textit{MedBridge-CT.Nodule} is a CT dataset for pulmonary nodule analysis.
\textit{MedBridge-MR} contains MRI datasets for lesion analysis.
\textit{MedBridge-PET/CT} contains PET/CT datasets for lesion analysis.
Across these sub-benchmarks, MedBridge-Bench supports lesion detection/classification, dense voxel-level segmentation, and out-of-distribution generalization assessment. Dataset compositions, splits, and preprocessing protocols are detailed in App.~\ref{app:benchmark}.

\subsection{Comparative Results}
\begin{figure*}[!t]
\vspace{-8pt}
    \centering
    \includegraphics[width=\textwidth]{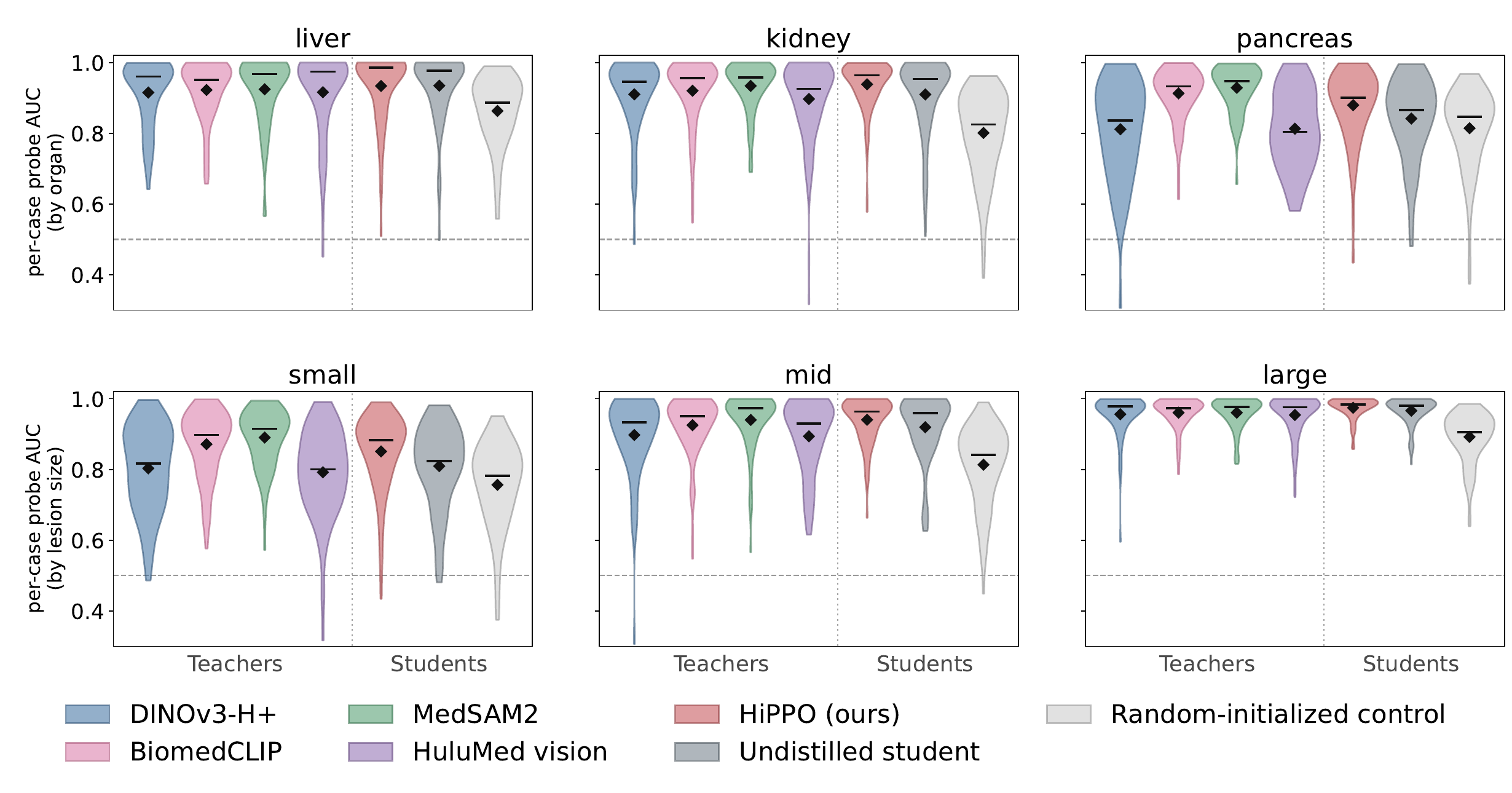}
    \caption{\textbf{Per-case lesion--background separability} of four frozen teachers
and three student arms under a shared 5-fold cross-validated linear probe on
projected $14{\times}14$ features at encoder stage \textit{s3}. The teachers provide separable lesion-related
features, while the distilled student surpasses its undistilled counterpart
and approaches the teacher range, confirming feature-level transfer.}
    \label{fig:sep_facets}
  \end{figure*}

\method{} delivers consistently strong results across lesion detection, segmentation, malignancy screening, and external evaluation. On \textit{MedBridge-CT.TumorExt}, it ranks first in macro BAcc, AUC, F1, and Dice, reaching a macro AUC of $90.33\%$ and a macro Dice of $52.41\%$ (Tab.~\ref{tab:lesion_detection}); the improvements are supported by paired bootstrap intervals and multiplicity-corrected DeLong tests (Figs.~\ref{fig:roc_macro_ci} and~\ref{fig:stats_abdomenatlas30}). This advantage persists on the external liver, pancreas, and kidney cohorts, where thresholds calibrated on the IID cohort are kept fixed and \method{} ranks first on each cohort, with AUCs of $86.50\%$--$93.22\%$ (Tab.~\ref{tab:external_cohorts}). It also achieves the best macro results in six-class malignancy screening, including a macro AUC of $89.33\%$ (Tab.~\ref{tab:pancancer_grouped_6class}). Beyond abdominal CT, we retain the same architecture and distillation framework while adopting dataset-specific training settings for stroke MRI, PET/CT, and thoracic CT. \method{} leads the reported stroke-MRI metrics, the thoracic-CT nodule metrics, and the PET/CT detection results (Tab.~\ref{tab:four_datasets_no_macro}). \textbf{Together, these results show that its gains are not confined to a single organ, imaging protocol, or modality.} Besides, a shared head-free linear probe evaluates whether the features themselves encode lesion evidence (Fig.~\ref{fig:sep_facets}). All frozen encoders are evaluated with the same lesion-versus-background readout, so the resulting \emph{probe AUC} measures representation separability rather than downstream detection performance. The teachers achieve probe AUCs of $0.886$--$0.930$, \textbf{confirming that their supervision is lesion-related.} Under the same training schedule, distillation raises the student's probe AUC from $0.898$ to $0.922$ at the probed encoder stage, bringing its representation into the teacher range. \textbf{This result shows that distillation improves lesion--background separability directly at the representation level.}

      \begin{table*}[ht]
    \centering
        \setlength{\tabcolsep}{3.3pt}     
    \renewcommand{\arraystretch}{0.94}   
    \fontsize{6.3}{7.7}\selectfont 
    \caption{Lesion-level classification results on the MedBridge-CT.TumorInt\{organ\}. Group-wise scores are arithmetic means over member classes; macro metrics average all 6 classes (\%). $\text{Se}_{@95}$: sensitivity at specificity $\geq 95\%$; $\text{Sp}_{@95}$: specificity at sensitivity $\geq 95\%$. }
    \label{tab:pancancer_grouped_6class}
     \hspace*{-\tabcolsep}%
    \begin{tabular}{l ccc ccc ccc c c c}
    \toprule
    \multirow{2}{*}{\textbf{Model}} 
    & \multicolumn{3}{c}{\textbf{Lung (\%)}} 
    & \multicolumn{3}{c}{\textbf{Abdominal Solid (\%)}} 
    & \multicolumn{3}{c}{\textbf{Abdominal Hollow (\%)}}
    & \multirow{2}{*}{\textbf{AUC}$_{\textbf{}}$} 
    & \multirow{2}{*}{${\text{Se}_{@95}}_{\textbf{}}$} 
    & \multirow{2}{*}{${\text{Sp}_{@95}}_{\textbf{}}$} \\
    \cmidrule(lr){2-4}\cmidrule(lr){5-7}\cmidrule(lr){8-10}
     & \textbf{AUC} & $\text{Se}_{@95}$ & $\text{Sp}_{@95}$ 
     & \textbf{AUC} & $\text{Se}_{@95}$ & $\text{Sp}_{@95}$ 
     & \textbf{AUC} & $\text{Se}_{@95}$ & $\text{Sp}_{@95}$ & & & \\
    \midrule
        nnU-Net~\citep{isensee2021nnu}
        & 89.35 &49.61 & 54.78
        & 79.20 & 15.78 & 43.31
        & 65.19 & 4.35 & 33.76
        & 78.56 & 19.51 & 43.63 \\

        SwinUNETR~\citep{hatamizadeh2021swin}
        & 74.60 & ~0.00 & 35.67
        & 54.55 & ~0.00 & 19.11
        & 30.60 & ~0.00 & 5.10
        & 53.90 & ~0.00 & 19.53 \\
        3D UX-Net~\citep{lee20223d}
        & 81.75 & ~0.00 & 53.50
        & 62.14 & ~0.00 & 31.37
        & 36.61 & ~0.00 & 14.65
        & 61.15 & ~0.00 & 32.27 \\

        CLIP-driven~\citep{liu2023clip}
        & 83.38 & 32.56 & 56.69
        & 66.86 & ~5.38 & 21.97
        & 46.16 & ~0.00 & 11.46
        & 66.16 & ~9.01 & 26.01 \\
        TransUNet~\citep{chen2024transunet}
            & 92.81 & \underline{55.81} & 68.79
            & \underline{89.17} & \textbf{58.39} & \underline{51.43}
            & 63.89 & \underline{8.70} & 26.11
            & 85.56 & \underline{49.68} & 50.11 \\

        UniMiSS+~\citep{xie2024unimiss+}
        & 69.50 & ~0.00 & 33.76
        & 52.67 & ~0.00 & 25.00
        & 28.99 & ~0.00 & 3.82
        & 51.53 & ~0.00 & 22.93 \\
        VoCo~\citep{wu2024voco}
        & 80.17 & 20.16 & 42.04
        & 60.19 & ~4.72 & 21.18
        & 32.35 & ~0.00 & 3.82
        & 58.88 & ~6.50 & 21.76 \\

      U-Mamba~\citep{ma2024u}
        & 83.09 & 37.21 & 52.87
        & 67.06 & ~3.91 & 23.89
        & 47.83 & ~0.00 & 29.94
        & 66.53 & ~8.81 & 29.72 \\
        SuPreM~\citep{li2024well}
        & 74.41 & ~0.00 & 44.59
        & 55.76 & ~0.00 & 24.04
        & 34.31 & ~0.00 & 7.01
        & 55.29 & ~0.00 & 24.63 \\

        GF-Screen~\citep{wu2026glance}
        & \underline{93.73} & 28.68 & \textbf{79.62}
        & 86.45 & 23.06 & 45.22
        & \underline{83.74} & ~0.00 & \textbf{70.70}
        & \underline{87.21} & 20.15 & \underline{55.20} \\
    \midrule
           \textbf{\method  (ours)} 
        & \textbf{94.08} & \textbf{69.77} & \underline{74.52}
        & \textbf{89.48} & \underline{52.68} & \textbf{61.46}
        & \textbf{84.01} & \textbf{21.74} & \underline{69.43}
        & \textbf{89.33} & \textbf{50.37} & \textbf{64.97} \\
    \bottomrule
    \end{tabular}
\end{table*}

    \begin{table*}[htp]
            \centering
           \setlength{\tabcolsep}{3pt}
        \renewcommand{\arraystretch}{0.94}
        \fontsize{6.3}{7.7}\selectfont
            \caption{Results on the \textbf{MedBridge-CT.Nodule}, \textbf{MedBridge-MR} and \textbf{MedBridge-PET/CT} sub-benchmarks, the last as separate segmentation (\textbf{-Seg}) and classification (\textbf{-Cls}) tasks; \textbf{M.B.} abbreviates \textbf{MedBridge} in the header. }
            
            \label{tab:four_datasets_no_macro}
             \hspace*{-\tabcolsep}%
            \begin{tabular}{l ccc ccc cccc ccc}
            \toprule
            \multirow{2}{*}{\textbf{Model}}
            & \multicolumn{3}{c}{\textbf{M.B.-CT.Nodule}}
            & \multicolumn{3}{c}{\textbf{M.B.-MR}} & \multicolumn{3}{c}{\textbf{M.B.-PET/CT-Seg}}
            & \multicolumn{4}{c}{\textbf{M.B.-PET/CT-Cls}} \\
            \cmidrule(lr){2-4}
            \cmidrule(lr){5-7}
             \cmidrule(lr){8-10}
            \cmidrule(lr){11-14}
            & \textbf{BAcc} & \textbf{AUC} & \textbf{F1}
            & \textbf{Dice}& ~\textbf{NSD} & \textbf{HD95 ($\downarrow$)}
            & \textbf{Dice }& ~\textbf{NSD} & \textbf{HD95 ($\downarrow$)} & \textbf{Dice }
            & \textbf{BAcc} & \textbf{AUC} & \textbf{F1}\\
            \midrule

              nnU-Net~\citep{isensee2021nnu} & 75.10 & 82.30 & 32.65 & \underline{77.70} & \underline{85.44} & 19.23& 84.59 & \underline{68.40} & 13.35 & 64.25 & 82.04 & 86.82 & 86.76  \\

          SwinUNETR~\citep{hatamizadeh2021swin} & 71.31 & 79.13 & 29.72 & 74.17 & 82.96 & ~8.86 & 83.58 & 65.68 & 12.26 & 62.08 & 79.31 & 83.41 & 84.44  \\
          3D UX-Net~\citep{lee20223d} & 74.64 & 82.01 & 33.77 & 75.92 & 84.40 & ~9.20 & 84.76 & 65.63 & \underline{11.20} & 62.59 & 68.80 & 69.41 & 79.53  \\   

          CLIP-driven~\citep{liu2023clip} & 67.19 & 71.98 & 25.20 & 76.53 & 85.06 & ~6.38 & 82.42 & 63.02 & 19.33 & 61.92 & 78.89 & 83.98 & 82.17  \\
          TransUNet~\citep{chen2024transunet} & 76.42 & \underline{83.41} & 37.91 & 74.95 & 82.23 & 27.82& 77.71 & 53.01 & 16.94 & 61.69 & \underline{85.75} & \underline{91.48} & \underline{88.38}  \\

          UniMiSS+~\citep{xie2024unimiss+} & 75.83 & 82.08 & \underline{42.42} & 76.13 & 85.33 & ~\underline{5.81} & 83.65 & 62.79 & 16.17 & 61.52 & 68.14 & 68.00 & 82.91  \\   
          VoCo~\citep{wu2024voco} & 68.48   & 74.41 & 30.41 & 76.20    & 84.77 & 10.14 & \underline{84.86}     & 66.08 & 23.32 & \underline{64.56} & 74.19 & 80.14 & 81.64\\

          U-Mamba~\citep{ma2024u} & \underline{78.27} & 80.68 & 39.57 & 75.03 & 84.51 & ~7.30 & 83.68 & 65.00 & 13.62 & 61.31 & 73.00 & 76.74 & 79.30  \\   
                SuPreM~\citep{li2024well} & 73.06 & 76.85 & 29.46 & 75.75 & 84.00 & 15.29& 84.18 & 65.74 & \textbf{11.13} & 63.92 & 75.53 & 77.51 & 84.53  \\
          \midrule
      \textbf{\method(ours)}  & \textbf{80.22} & \textbf{85.61} & \textbf{43.86} & \textbf{79.00} & \textbf{87.15} & ~\textbf{5.69} & \textbf{85.21} & \textbf{68.49} & 12.44 & \textbf{65.97} & \textbf{88.69} & \textbf{93.78} & \textbf{91.67}  \\
            \bottomrule
            \end{tabular}
        \end{table*}

\begin{table}[t]
    \centering
    \footnotesize
    \setlength{\tabcolsep}{2.4pt}
    \renewcommand{\arraystretch}{0.97}
    \fontsize{6.3}{7.7}\selectfont   
    \caption{Mechanism ablations on \textit{MedBridge-CT.TumorExt} (performances are macro-averaged over three lesion classes). (a) varies the teacher pool; (b) varies the rollout policy and the number of codebooks $R$ sharing one reward definition, each of size $M$ and read by its own gate head  and the teacher-weighting rule.}
    \label{tab:ablation_mechanism_macro}
    
    \newcolumntype{L}{>{\raggedright\arraybackslash}p{28mm}}%

    \begin{tabular}[t]{@{}Lccccrrr@{}}
    \multicolumn{8}{@{}l}{\textit{(a) Teacher pool (student always included)}}\\
    \toprule
    \textbf{Variant} & \textbf{Bio.} & \textbf{DINO} & \textbf{MedS.} & \textbf{Priv.} & \textbf{AUC} & \textbf{BAcc} & \textbf{F1~~} \\
    \midrule
    Baseline  &       &       &       &       & 66.00 & 66.98 & 40.60 \\
    \midrule
    \multirow{3}{*}{HiPPO-S}
            & $\checkmark$ &       &       &       & 88.88 & 82.00 & 57.62 \\
    
            &       & $\checkmark$ &       &       & 88.57 & 81.28 & 59.60 \\
    
            &       &       & $\checkmark$ &       & 89.30 & 82.96 & 61.01 \\
    \midrule
    \multirow{4}{*}{HiPPO-M}
            & $\checkmark$ &       & $\checkmark$ & $\checkmark$ & 87.92 & 78.52 & 56.44 \\
    
            &       & $\checkmark$ & $\checkmark$ & $\checkmark$ & 89.28 & 81.38 & 60.17 \\
    
            & $\checkmark$ & $\checkmark$ &       & $\checkmark$ & 87.61 & 78.74 & 56.45 \\
    
            & $\checkmark$ & $\checkmark$ & $\checkmark$ &       & 88.77 & 82.27 & 59.17 \\
         \midrule
         HiPPO-M (full version)   & $\checkmark$ & $\checkmark$ & $\checkmark$ & $\checkmark$ & \textbf{90.33} & \textbf{83.54} & \textbf{61.29} \\
    \bottomrule
    \end{tabular}%
    \hfill
    \begin{minipage}[t]{0.5\textwidth}
        \centering
        \begin{tabular}[t]{@{}Lrrr@{}}
        \multicolumn{4}{@{}l}{\textit{(b) Rollout policy and codebook}}\\
        \toprule
        \textbf{Variant} & \textbf{AUC} & \textbf{BAcc} & \textbf{F1~~} \\
        \midrule
        Deterministic projection
                & 89.69 & 83.06 & 57.59 \\
                Soft mixture  & 88.99 & 82.36 & 61.59  \\
        Input-independent dropout
                & 89.25 & 82.46 & 57.48 \\
        Uniform random rollout
                & 88.69 & 82.15 & 58.15 \\
                 weighted-mix teacher
                & 89.28 & 82.62 & 60.10 \\
        AM-RADIO-style
                & 88.62 & 82.01 & 56.41 \\
        \midrule
        w/o codebook-GRPO term
                & 89.49 & 82.88 & 57.18 \\
        w/o weight unification
                & 88.82 & 81.56 & 59.25 \\
        \midrule
        \multicolumn{3}{@{}l}{\emph{Codebooks} $R$ \,($K{=}3$ experts, $M{=}64$ fixed)}\\
        $R{=}2$
                & 89.34 & 82.91 & \textbf{61.92} \\
        $R{=}3$
                & 83.04 & 75.17 & 51.01 \\

        \midrule
        \textbf{\method\ (ours), $R{=}1$}
                & \textbf{90.33} & \textbf{83.54} & 61.29 \\
        \bottomrule
        \end{tabular}%
        
        %
        \raisebox{-\height}{\rule{0pt}{15pt}}%
        
    \end{minipage}
    \vspace{-8pt}
\end{table}

\subsection{Ablation Studies and Analysis}
Tab.~\ref{tab:ablation_mechanism_macro} evaluates \method{} variants under identical data, student architecture, and training schedule. Panel (a) confirms both the strength and the complementarity of these supervision sources. Each single-expert variant substantially outperforms the baseline, and combining all three visual experts with privileged semantic supervision achieves the best AUC, BAcc and F1. Removing any source consistently reduces all three metrics.

Panel (b) isolates the advantage of the proposed distillation strategy. The student-conditioned rollout attains higher AUC and BAcc than deterministic projection, soft mixture, input-independent dropout, and uniform random rollout, showing that the gain comes from learning discrete, sample-adaptive expert compositions rather than from projection, stochasticity, or feature mixing alone. Removing codebook-GRPO lowers all metrics and causes a particularly large F1 drop of $4.11$ points, demonstrating the importance of optimizing the rollout policy with teacher-relative rewards. Removing weight unification produces the largest joint decline in AUC and BAcc, confirming that feeding rollout-derived difficulty back into prioritized feature distillation is essential for converting the learned compositions into effective student supervision. A single codebook provides the strongest overall result: $R{=}2$ yields only a small F1 increase at the expense of AUC and BAcc, whereas $R{=}3$ degrades all metrics. The same panel contrasts our representation composition with teacher-level weighting. A simple weighted-teacher distillation and AM-RADIO-style mixing attain 89.28/60.10 and 88.62/56.41 (AUC/F1), both below the student-conditioned codebook (90.33/61.29), so the gain arises from composing representations rather than from merely reweighting teachers.

Additional ablations (Tab.~\ref{tab:additional_ablation_macro}) probe the remaining components. The privileged semantic branch depends on its structured tokens: token-order shuffle, content--slot shuffle, and removing the privileged input lower F1 to 60.84, 58.61 and 58.73. Performance is stable for 16--32 dense slices but degrades at 64 (54.75 F1). The rollout group size peaks at $G{=}8$, with $G{=}2$ and $G{=}16$ reducing F1 to 56.19 and 56.39. \textbf{Together, these results show that \method{} benefits not only from heterogeneous teachers, but specifically from their student-conditioned composition and the unified transfer of rollout feedback into feature learning.}

\section{Conclusion}

We presented \method{}, which distills cross-modal heterogeneous frozen foundation models
into a compact 3D medical vision student. A student-conditioned policy uses
visual-teacher feedback to select candidate representations and prioritize
dense feature distillation, while a frozen medical VLM provides privileged
semantic supervision from lesion-centered views available only during
training. We also established \textit{MedBridge-Bench}, integrating 19 public
datasets and three external cohorts over more than 18,000 volu-
metric CT, MRI, and PET/CT studies for case-level
lesion detection and voxel-level segmentation. Across these diverse settings,
\method{} achieves consistently strong performance, with particularly clear
advantages under distribution shift. All teachers, privileged inputs, and
policy modules are removed at inference, leaving only the compact student.
The current formulation is tailored to dense 3D medical vision and has been
evaluated with a fixed teacher pool; extending it to broader teacher families
and dimension-adaptive transfer across 2D medical images and 4D spatiotemporal medical data remains future work.


\bibliographystyle{assets/plainnat}
\bibliography{paper}

\newpage
\beginappendix

\section{Benchmark Details}\label{app:benchmark}
   
\subsection{Benchmark Scope and Task Settings}
 We construct \benchmark with 20{,}752 scored instances from 18{,}658 unique studies to
    evaluate the distilled student alongside task-specific models and generalist medical
    foundation models. It comprises five sub-benchmarks, \textit{MedBridge-CT.TumorExt},
    \textit{MedBridge-CT.TumorInt}, \textit{MedBridge-CT.Nodule}, \textit{MedBridge-MR}, and
    \textit{MedBridge-PET/CT} (abbreviated as \textit{M.B.} in tables), assembled from 19 public
    datasets and three private clinical cohorts spanning CT, MRI (DWI), and PET/CT.
\begin{itemize}[leftmargin=1.46em, labelsep=0.5em, itemsep=3pt, topsep=3pt, parsep=0pt]
    \item \textbf{Studies and scored instances.}
    A \emph{study} denotes one 3D image series and is used interchangeably with \emph{case} and,
    in the dataset descriptions, \emph{volume}; one patient may contribute multiple studies.
    A \emph{scored instance} normally corresponds to one study. The exception is
    \textit{MedBridge-CT.Nodule}, where 4{,}069 thin-slice chest CT studies yield 6{,}163
    nodule-level instances because each study may contain multiple annotated nodules. Some sources are listed twice in Tab.~\ref{tab:benchmark_composition} but counted only once in the benchmark totals. The table therefore sums to 23{,}776 instances, 3{,}024 more than the de-duplicated total of 20{,}752; the same difference applies to study counts.

    \item \textbf{Task design.}
    Two output levels are used. Case-level lesion detection matches clinical reading and is
    reported wherever a cohort supplies case- or lesion-level labels; voxel-level segmentation is
    reported wherever masks exist, as it distinguishes accurate lesion localization from responses
    to merely plausible regions and naturally measures knowledge transfer from dense visual
    teachers. Which of the two levels applies is stated in the Task paragraph of each
    sub-benchmark below. \textit{MedBridge-CT.Nodule} further evaluates nodule-level
    benign-versus-malignant classification, requiring fine-grained morphological reasoning and
    allowing multiple scored instances per study.

    \item \textbf{Sub-benchmark roles.}
    \textit{MedBridge-CT.TumorExt} combines in-distribution training and evaluation with both IID and organ-specific OOD cohorts to measure transfer, whereas \textit{MedBridge-CT.TumorInt}
    evaluates multiple tumor classes within a unified pan-cancer collection. Both include
    lesion-free controls for clinically meaningful detection evaluation.
    \textit{MedBridge-MR} evaluates ischemic-stroke lesion analysis in DWI images, while
    \textit{MedBridge-PET/CT} provides the only cross-modal setting and comprises an mCRPC
    segmentation task (\textit{MedBridge-PET/CT-Seg}) and a whole-body classification task over four tumor types and lesion-free controls (\textit{MedBridge-PET/CT-Cls}).

    \item \textbf{Evaluation.}
    For multi-class datasets, we report class-wise scores together with macro averages to
    characterize both category-specific performance and overall performance without weighting
    classes by their sample frequencies. Detection is evaluated using the threshold-free AUC and the threshold-dependent sensitivity,
    specificity, F1, and balanced accuracy (BAcc). Unless otherwise noted, threshold-dependent
    metrics are computed at each model's Youden-index operating point; a fixed threshold of 0.5 is used where specified. We additionally report $\text{Se}_{@95}$, the sensitivity attained at specificity $\geq 95\%$, and $\text{Sp}_{@95}$, the specificity attained at sensitivity $\geq 95\%$, reflecting clinically relevant screening and rule-out operating points. Segmentation is evaluated using Dice for regional overlap and, where masks are available, normalized surface Dice at a 2\,mm tolerance and the 95th-percentile Hausdorff distance (HD95; mm; lower is better). The latter metrics characterize boundary agreement and worst-case boundary errors beyond volumetric overlap. Dice is averaged over lesion-positive cases only.

    \item \textbf{Benchmark composition.}
    Tab.~\ref{tab:benchmark_composition} summarizes the instance count, modality, anatomical
    region, disease, train/test split, and data source for each sub-benchmark.
\end{itemize}

\begin{table*}[t]
    \centering
    \setlength{\tabcolsep}{3pt}
        \renewcommand{\arraystretch}{0.97}
          \fontsize{6.3}{7.7}\selectfont  
    \caption{Composition of MedBridge-Bench: instance count, modality, anatomical region, disease,
split, and source for each sub-benchmark.}
    \label{tab:benchmark_composition}
    \begin{tabular}{p{24mm} p{17mm} p{31mm} p{20mm} p{36mm}}
    \toprule
    \textbf{Sub-benchmark / dataset} & \textbf{Modality} & \textbf{Region -- disease / lesion class}
      & \textbf{Instances} (\textbf{train/ test}) & \textbf{Source} \\
    \midrule
    \textit{M.B.-CT.TumorExt} (IID) & CT & Liver, kidney, pancreas -- tumor & 9{,}262
      (8{,}336\,/\,926) & AbdomenAtlas3.0~\citep{bassi2025radgpt}\\
    \textit{M.B.-CT.TumorExt} (OOD)& CT & Liver, pancreas, kidney -- tumor
      & 1{,}846 ( --\,/\,1{,}846) & WAW-TACE~\citep{bartnik2024waw}, PLC-CECT~\citep{luo2025primary}, PanTS ~\citep{li2026pants}, TCGA-KIRC~\citep{akin2016tcga_kirc}, TCGA-KICH~\citep{linehan2016tcga_kich}, Merlin~\citep{blankemeier2026merlin}, Private (single center)\\
    \midrule
    \textit{M.B.-CT.TumorInt} & CT & Lung, liver, kidney, pancreas, colon, adrenal -- tumor & 4{,}541 ( 3{,}827\,/\,714) &Pancancer~\citep{wu2026glance}, NSCLC-Radiomics~\citep{aerts2014nsclc_radiomics}, NSCLC-Radiogenomics~\citep{bakr2017nsclc_radiogenomics}, MSD (Medical Segmentation Decathlon)~\citep{antonelli2022medical}, WAW-TACE~\citep{bartnik2024waw}, HCC~\citep{morshid2019machine}, PANORAMA~\citep{alves_2024_11034178}, KiTS23~\citep{heller2023kits23}, Adrenal-Ki67-Seg~\citep{moawad2023adrenal_acc_ki67}, AbdomenAtlas~\citep{bassi2025radgpt}  \\
    \midrule
    \textit{M.B.-CT.Nodule} & CT & Lung -- pulmonary nodule, benign / malignant & 6{,}163 
      (4{,}892\,/\,1{,}271) & LUNA25~\citep{peeters_2025_14223624}\\
    \midrule
    \textit{M.B.-MR} & MRI (DWI) & Brain -- acute ischemic stroke & 250
      (200\,/\,50) & ISLES'22~\citep{hernandez_petzsche_2022_7960856}\\
    \midrule
    \textit{M.B.-PET/CT-Seg} & CT\,+\,PSMA & Prostate / pelvis -- mCRPC & 100
      (80\,/\,20) & DEEP-PSMA~\citep{jackson_2025_15281784} \\
    \textit{M.B.-PET/CT-Cls} & CT\,+\,FDG\,/\,PSMA & Whole-body -- melanoma, lung ca.,
      lymphoma, prostate ca.; lesion-free & 1{,}614 (1{,}291\,/\,323) &PSMA-FDG-PET-CT-Lesions~\citep{gatidis_2024_6gjsg-zcg93} \\
    \bottomrule
    \end{tabular}
\end{table*}

\subsection{MedBridge-CT.TumorExt}

Except where noted, every source below is used as released: we re-derive labels and case-level
targets but do not modify the imaging.

\paragraph{Task.}
Case-level tumor detection in liver, kidney and pancreas, each lesion class scored one-vs-rest
against lesion-free controls, together with voxel-level segmentation wherever masks exist.
Evaluation has two arms: an in-distribution (IID) arm on which models are trained and internally
evaluated, and an out-of-distribution (OOD) arm of three organ-specific external cohorts that is
held out entirely, so this sub-benchmark carries the transfer measurements.

\paragraph{Split.}
The IID arm contains 9{,}262 scored instances, 8{,}336 for training and 926 for evaluation,
following the split released with AbdomenAtlas3.0 (Tab.~\ref{tab:benchmark_composition}). The OOD
arm contains 1{,}846 evaluation-only cases that overlap neither IID partition: 630 liver, 750
pancreas and 466 kidney, with per-cohort counts and contrast-phase composition in
Tab.~\ref{tab:external_cohorts_sources}. For PanTS we removed every case overlapping the IID
partition, leaving a leakage-free subset of 700. Case-level decision thresholds were determined
once for each model using the Youden index on the IID cohort and were subsequently frozen for all
OOD evaluation. For \method{} the case-level score behind all three external tables is the
classification-head output of the single forward pass defined in Sec.~\ref{sec:overview}, at the
same frozen thresholds as Tab.~\ref{tab:external_cohorts}; the baselines are scored from their
segmentation masks in all three. The balanced accuracies implied by
Tab.~\ref{tab:external_size_sens} and Tab.~\ref{tab:external_roc95} therefore reproduce
Tab.~\ref{tab:external_cohorts} exactly. Detection and segmentation metrics are reported for the liver and pancreas
cohorts, whereas the kidney cohort is evaluated at the case level using BAcc, AUC and F1;
kidney-tumor Dice is not reported because the selected external kidney cohorts do not provide
compatible voxel-level tumor masks. Dice is averaged over lesion-positive cases only.

\paragraph{Data sources.}
The IID arm draws on a single source. \textbf{AbdomenAtlas3.0}~\citep{bassi2025radgpt} is the
tumor-centric abdominal CT corpus released with RadGPT, covering liver, kidney and pancreatic
tumors. It pools many public abdominal cohorts from multiple institutions and is therefore
heterogeneous in scanner, reconstruction kernel, slice thickness and contrast phase; tumor masks
are semi-automatic and revised by board-certified radiologists, and each study carries a radiology
report.
The OOD arm draws on six public cohorts and one private set across the three organ arms.
\emph{Liver:} \textbf{WAW-TACE}~\citep{bartnik2024waw} is a single-center
hepatocellular-carcinoma cohort from the Medical University of Warsaw treated with transarterial
chemoembolization, providing four contrast phases (non-contrast, arterial, portal-venous, delayed)
with hand-drawn tumor segmentations, organ masks, precomputed radiomics and clinical data.
\textbf{PLC-CECT}~\citep{luo2025primary} is a single-center four-phase resource (plain, arterial,
venous, delayed) built for subtype-level differential diagnosis of HCC versus ICC versus
cHCC-CCA, with liver and lesion masks.
\emph{Pancreas:} \textbf{PanTS}~\citep{li2026pants} is a large multi-institutional pancreatic
tumor segmentation set with expert-validated voxel-wise labels that separates PDAC, neuroendocrine
tumors, cystic neoplasms and non-neoplastic cysts, shipped with nnU-Net baselines.
\emph{Kidney:} \textbf{TCGA-KIRC}~\citep{akin2016tcga_kirc} is the TCGA imaging companion for
clear-cell renal cell carcinoma, joining CT and MR to histopathology, genomic and clinical records
by shared case identifier. \textbf{TCGA-KICH}~\citep{linehan2016tcga_kich} is the corresponding
companion for chromophobe renal cell carcinoma, distinguished by the same radiogenomic linkage
rather than by dense lesion annotation.
\textbf{Merlin}~\citep{blankemeier2026merlin} is a single-center abdominal CT corpus with paired radiology reports, used here as the external kidney arm's sole public source of report-derived lesion-negative controls and affirmative renal-lesion cases.All three arms additionally draw lesion-negative controls from the private cohort described under
Ethical considerations below.

\paragraph{Source-matched origin control.}
Because the lesion-positive cases and the lesion-negative controls of the external kidney arm come
from different sources, a detector could in principle exploit data origin rather than lesion status.
To rule out this shortcut, the arm includes a source-matched public cohort (Merlin; 44 lesion-positive
and 100 lesion-negative cases with identical acquisition and processing). Within this single source, origin is
constant, so any origin-only decision rule is at chance (AUC $50.00$). Our model nevertheless attains
AUC $96.30$ (sensitivity $84.09\%$, specificity $95.00\%$), using the internal-calibration threshold
held fixed with no external refitting. At that same threshold the false-positive rate is essentially
identical across negative origins ($5.00\%$ on the public source-matched negatives vs.\ $5.33\%$ on the
private healthy controls), and sensitivity is consistent across positive sources ($84.09\%$ on the
source-matched cohort vs.\ $86.64\%$ on the registry cohorts). Lesion discrimination therefore persists
when source is held fixed, which a source shortcut cannot explain.

\paragraph{Ethical considerations.}
The public cohorts were accessed and used in accordance with their respective data-use
agreements and licenses. To provide lesion-negative controls for external case-level
evaluation, we additionally collected 175 retrospective cases from partner hospitals:
50 for liver, 50 for pancreas, and 75 for kidney. Collection and use of these cases
were approved by the relevant institutional review board (IRB). All private scans
were de-identified before analysis and were used exclusively for external evaluation;
they were not used for model training, checkpoint selection, hyperparameter tuning,
or decision-threshold calibration.

\begin{table*}[t]
    \centering
    \footnotesize
    \setlength{\tabcolsep}{4pt}
       \renewcommand{\arraystretch}{0.97}
          \fontsize{6.3}{7.7}\selectfont 
    \caption{Data sources and case-level composition of the external cohorts (Tab.~\ref{tab:external_cohorts}). Values denote case counts. Pooled rows sum all listed cohorts (public and private). Phase abbreviations: A\,=\,arterial, V\,=\,venous/portal, D\,=\,delayed, NC\,=\,non-contrast, CE\,=\,contrast-enhanced. $^\dagger$Phase partially recorded in source DICOMs.}
    \label{tab:external_cohorts_sources}
    \resizebox{\textwidth}{!}{%
    \begin{tabular}{@{} l l l l lr r r @{}}
    \toprule
    \textbf{Organ} & \textbf{Cohort} & \textbf{Modality} & \textbf{Phase}&\textbf{Pathology}  & \textbf{Pos.} & \textbf{Neg.} & \textbf{Total}  \\
    \midrule

    \multirow{4}{*}{\textbf{Liver}}
     & WAW-TACE~\citep{bartnik2024waw}                & CT & A\,118 / V\,69 / D\,29 / NC\,3&  HCC & 219 & 0   & 219 \\
     & PLC-CECT~\citep{luo2025primary}&  CT & CE   &    HCC, ICC, cHCC-CCA            & 278 &  83  &361  \\
     & Private                    & CT & NC    &             --              & 0   & 50 & 50  \\
    \cmidrule(l){2-8}
     & \emph{Liver pooled}        & CT & Mixed   &                         & \textbf{497} & \textbf{133}   & \textbf{630} \\

    \midrule

 & PanTS (leakage-free)~\citep{li2026pants} & CT & V\,265 / NC\,289 / A\,139 / D\,7
       & PDAC, pNET, cystic neoplasm, cystic non-neoplastic lesion & 186 & 514 & 700 \\
     & Private & CT & NC & -- & 0 & 50 & 50 \\
    \cmidrule(l){2-8}
    \multirow{-3}{*}{\textbf{Pancreas}}
     & \emph{Pancreas pooled} & CT & Mixed & & \textbf{186} & \textbf{564} & \textbf{750} \\

    \midrule

    \multirow{5}{*}{\textbf{Kidney}}
     & TCGA-KIRC~\citep{akin2016tcga_kirc}                & CT & Mixed$^\dagger$   &      Clear Cell Carcinoma          & 235 & 0   & 235 \\
     & TCGA-KICH~\citep{linehan2016tcga_kich}                 & CT & Mixed$^\dagger$   &     Chromophobe             & 12  & 0   & 12  \\
     & Merlin~\citep{blankemeier2026merlin}                & CT & V\,143 / A\,1     &    Renal lesion (benign vs.\ malignant not distinguished)       & 44  & 100 & 144 \\
     & Private                    & CT & NC            &       --            & 0   & 75 & 75 \\
    \cmidrule(l){2-8}
     & \emph{Kidney pooled}       & CT & Mixed      &                  & \textbf{291} & \textbf{175}   & \textbf{466} \\
    \bottomrule
    \end{tabular}%
    }
\end{table*}

\subsection{MedBridge-CT.TumorInt}

\paragraph{Task.}
Lesion-level classification over six tumor classes spanning lung, liver, kidney, pancreas, colon
and adrenal within one unified pan-cancer collection, reported per class and as macro averages,
with lesion-free controls so that detection stays clinically meaningful. Evaluation is internal
only.

\paragraph{Split.}
4{,}541 scored instances: 3{,}827 for training and 714 for evaluation
(Tab.~\ref{tab:benchmark_composition}).

\paragraph{Data sources.}
Ten sources are pooled. The \textbf{Pan-cancer Dataset}~\citep{wu2026glance} is an aggregated
chest-and-abdomen CT screening corpus with voxel-level lesion masks over nine categories and
radiology-report-verified lesion-free controls.
\textbf{NSCLC-Radiomics}~\citep{aerts2014nsclc_radiomics} is the imaging backbone of the study
that decoded tumor phenotype noninvasively: pretreatment radiotherapy-planning CT with
gross-tumor-volume delineations by radiation oncologists and clinical outcome data, now the
canonical public radiomics benchmark.
\textbf{NSCLC-Radiogenomics}~\citep{bakr2017nsclc_radiogenomics} extends the same NSCLC cases
with PET/CT and paired multi-omic annotations (EGFR, KRAS, ALK, RNA-seq) alongside voxel-level
tumor segmentations. \textbf{MSD}~\citep{antonelli2022medical}, the Medical Segmentation
Decathlon, comprises ten multi-institutional organ-lesion segmentation tasks in CT and MRI, three
of them withheld as unseen mysteries. \textbf{HCC}~\citep{morshid2019machine} originates from a
single-center retrospective cohort at MD Anderson Cancer Center assembled to predict HCC response
to TACE, and provides pre-therapeutic contrast-enhanced CT with liver and tumor segmentations plus
BCLC staging and time-to-progression outcome data.
\textbf{PANORAMA}~\citep{alves_2024_11034178} is an international PDAC detection challenge on
standard-of-care contrast-enhanced CT whose reference standard is histopathology with at least
three years of follow-up. \textbf{KiTS23}~\citep{heller2023kits23} is the third iteration of the
Kidney and Kidney Tumor Segmentation challenge, with expert-validated masks for kidneys, renal
tumors and cysts on contrast-enhanced preoperative CT and a held-out test set.
\textbf{Adrenal-ACC-Ki67-Seg}~\citep{moawad2023adrenal_acc_ki67} pairs voxel-level
adrenocortical-carcinoma segmentations with the histopathological Ki-67 proliferation index for
imaging-based grade and prognosis prediction. \textbf{WAW-TACE}~\citep{bartnik2024waw} and
\textbf{AbdomenAtlas3.0}~\citep{bassi2025radgpt} are also included, both described under
\textit{MedBridge-CT.TumorExt}, which is why Tab.~\ref{tab:benchmark_composition} lists them twice
while the benchmark totals count them once.

\subsection{MedBridge-CT.Nodule}

\paragraph{Task.}
Nodule-level benign-versus-malignant classification on crops centered at each annotated nodule,
which demands fine-grained morphological reasoning and is the only setting in \benchmark where a
single study yields several scored instances.

\paragraph{Split.}
6{,}163 nodule-level instances drawn from 4{,}069 thin-slice chest CT studies: 4{,}892 for
training and 1{,}271 for evaluation (Tab.~\ref{tab:benchmark_composition}). The partition is made
at patient level and stratified by malignancy, so that no patient appears on both sides.

\paragraph{Data source.}
\textbf{LUNA25}~\citep{peeters_2025_14223624} is the successor to LUNA16, built on retrospective
multi-center low-dose screening chest CT from the National Lung Screening Trial. Its target is
malignancy risk per lesion rather than detection or segmentation, and it supports direct
comparison against radiologist performance.

\subsection{MedBridge-MR}

\paragraph{Task.}
Ischemic-stroke lesion analysis in diffusion-weighted MRI, evaluated at voxel level with Dice,
normalized surface Dice and HD95.

\paragraph{Split.}
250 scored instances: 200 for training and 50 for evaluation
(Tab.~\ref{tab:benchmark_composition}). The partition is fixed at patient level and stratified by
lesion volume.

\paragraph{Data source.}
\textbf{ISLES'22}~\citep{hernandez_petzsche_2022_7960856} targets acute-to-subacute ischemic
stroke lesion segmentation and is multi-center and multi-vendor (1.5\,T and 3\,T
Siemens/Philips), providing FLAIR, DWI, ADC and expert-corrected lesion masks whose size, number
and location vary widely across cases. Its public test labels are unavailable, which is why we
fix our own patient-level split. Only DWI is used, because the sequences are not
inter-registered.

\subsection{MedBridge-PET/CT}

\paragraph{Task.}
The only cross-modal setting in \benchmark, with CT and PET read jointly, and the only one that
splits into two tasks. \textit{MedBridge-PET/CT-Seg} segments mCRPC in the prostate and pelvis
and is scored with Dice, normalized surface Dice and HD95. \textit{MedBridge-PET/CT-Cls}
classifies whole-body studies over four tumor types (melanoma, lung cancer, lymphoma, prostate
cancer) against lesion-free controls and is scored with BAcc, AUC and F1, with Dice additionally
reported from the available manual segmentations.

\paragraph{Split.}
\textit{-Seg}: 100 scored instances, 80 for training and 20 for evaluation.
\textit{-Cls}: 1{,}614 scored instances, 1{,}291 for training and 323 for evaluation
(Tab.~\ref{tab:benchmark_composition}). Both partitions are patient-disjoint: every fifth patient
is assigned to the \textit{-Seg} validation side, and the \textit{-Cls} split groups 1{,}023
training against 255 evaluation patients with zero overlap, 247 of them contributing more than one
study.

\paragraph{Data sources.}
\textbf{DEEP-PSMA}~\citep{jackson_2025_15281784} supplies \textit{-Seg}: dual-tracer
(PSMA\,+\,FDG) mCRPC PET/CT from Peter MacCallum Cancer Centre with independent expert contours
drawn separately for PSMA-avid and FDG-avid disease, enabling a direct tracer-avidity comparison.
We keep the PSMA studies only, giving 100 CT\,+\,PET pairs.
\textbf{PSMA-FDG-PET-CT-Lesions}~\citep{gatidis_2024_6gjsg-zcg93} supplies \textit{-Cls}: a
T\"ubingen whole-body PET/CT repository with two non-paired cohorts, an FDG arm covering melanoma,
lymphoma and lung cancer and a PSMA arm covering prostate cancer, with manually drawn tumor
segmentations and explicit lesion-free controls. The case-level label is derived as ``any tumor
voxel present''.

    \begin{figure*}[!t]
      \centering
      \includegraphics[width=\textwidth]{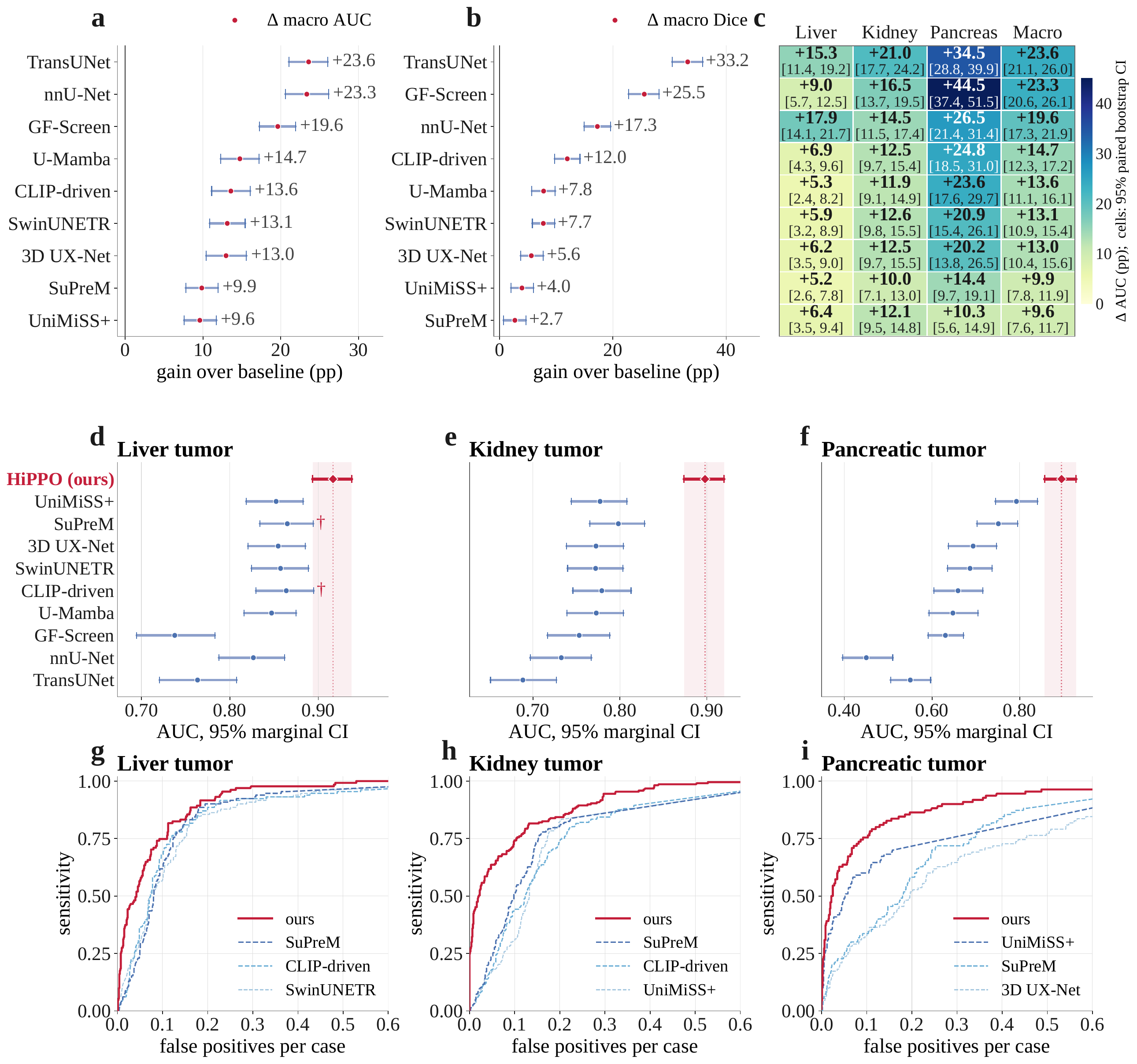}
      \caption{Statistical analysis on the internal test set of \textit{MedBridge-CT.TumorExt}.
\textbf{a.}~Macro-average $\Delta$AUC over three organs (95\% paired bootstrap CI, $N{=}2{,}000$).
\textbf{b.}~Macro-average $\Delta$Dice with 95\% paired bootstrap CI ($N{=}2{,}000$).
\textbf{c.}~Per-organ and macro $\Delta$AUC with 95\% bootstrap CIs.
\textbf{d--f.}~Per-organ lesion-level AUC per model (95\% marginal bootstrap CI, $N{=}2{,}000$). Shaded band and dotted line mark \method; $\dagger$ denotes marginal-CI overlap with \method (a weaker criterion than the paired tests in \textbf{a--c}).
\textbf{g--i.}~Per-organ case-level FROC curves.
All 27 paired DeLong comparisons and nine $\Delta$Dice tests remain significant after Holm--Bonferroni correction.}
      \label{fig:stats_abdomenatlas30}
    \end{figure*}

\section{Experiments Details}\label{app:results}
\subsection{Additional Results and Analysis}\label{app:summary_results}
\paragraph{Statistical analysis.} Fig.~\ref{fig:stats_abdomenatlas30} answers a question a table of point estimates cannot: whether the ordering survives resampling of the cases. Every interval in panels~\textbf{a--f} is a case-level percentile bootstrap with $N=2{,}000$ resamples at a fixed seed; the paired intervals of panels~\textbf{a--c} resample the same cases for both models, so an interval excluding zero states that \method{} wins on the same cases rather than merely on average. Panels~\textbf{d--i} then separate ranking from usability: the ROC panels show that the ordering is not produced by a single region of the curve, and the FROC panels price each operating point in false positives per case, which is the quantity a screening program actually pays. The correction is applied over all paired comparisons jointly, so the family-wise statement covers every organ--metric pair rather than each comparison in isolation; all 27 paired DeLong comparisons and the nine $\Delta$Dice tests remain significant after Holm--Bonferroni correction.

\begin{figure*}[h]
      \centering
      \includegraphics[width=\textwidth]{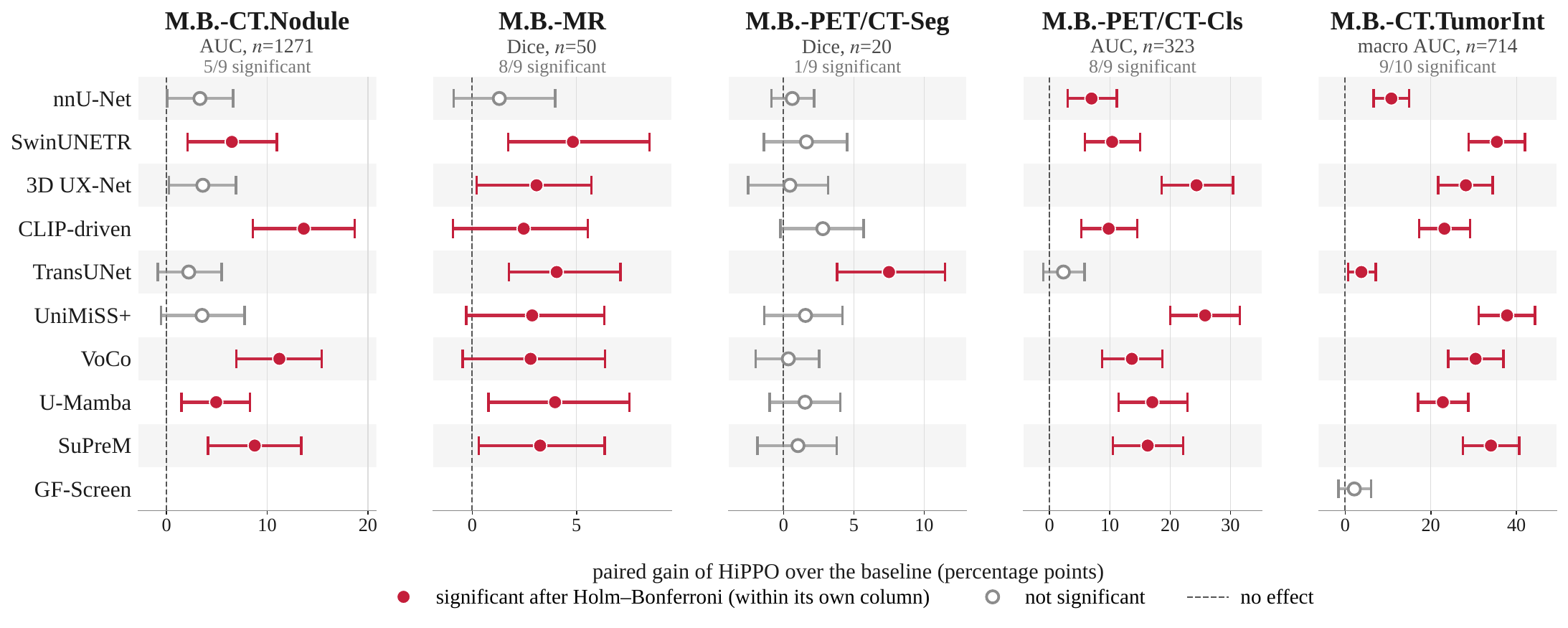}
      \caption{Paired gains of \method over every baseline on the five external
        sub-benchmarks, drawn as one matrix: rows are the baselines in table order,
        columns are the sub-benchmarks (the AUC and Dice columns of
        Tab.~\ref{tab:four_datasets_no_macro} and the macro AUC column of
        Tab.~\ref{tab:pancancer_grouped_6class}), each with its own horizontal scale.
        Whiskers are 95\% paired bootstrap CIs ($N{=}10{,}000$); filled markers survive
        Holm--Bonferroni correction within their own column (paired DeLong for the AUC
        columns, Wilcoxon signed-rank for the Dice columns) and hollow markers do not.
        Cohort size and the per-column significance count are given in the column
        headers; GF-Screen competes only on \textit{MedBridge-CT.TumorInt}.}
      \label{fig:stats_five}
    \end{figure*}

Figs.~\ref{fig:stats_abdomenatlas30} and~\ref{fig:stats_five} report paired
per-case gains of \method{} over every baseline, with 95\% bootstrap
intervals and Holm--Bonferroni correction within each comparison family.
Across 82 paired comparisons, every point estimate favors \method{}, and
67 remain significant after correction. The evidence is strongest on
\textit{MedBridge-CT.TumorExt}, where all 36 comparisons are significant, and
the improvements on the larger cohorts are often substantial rather than
merely statistically detectable. The paired analysis thus shows a consistent
direction of improvement across the benchmark.

\begin{figure*}[h]
    \centering
    \includegraphics[width=\textwidth]{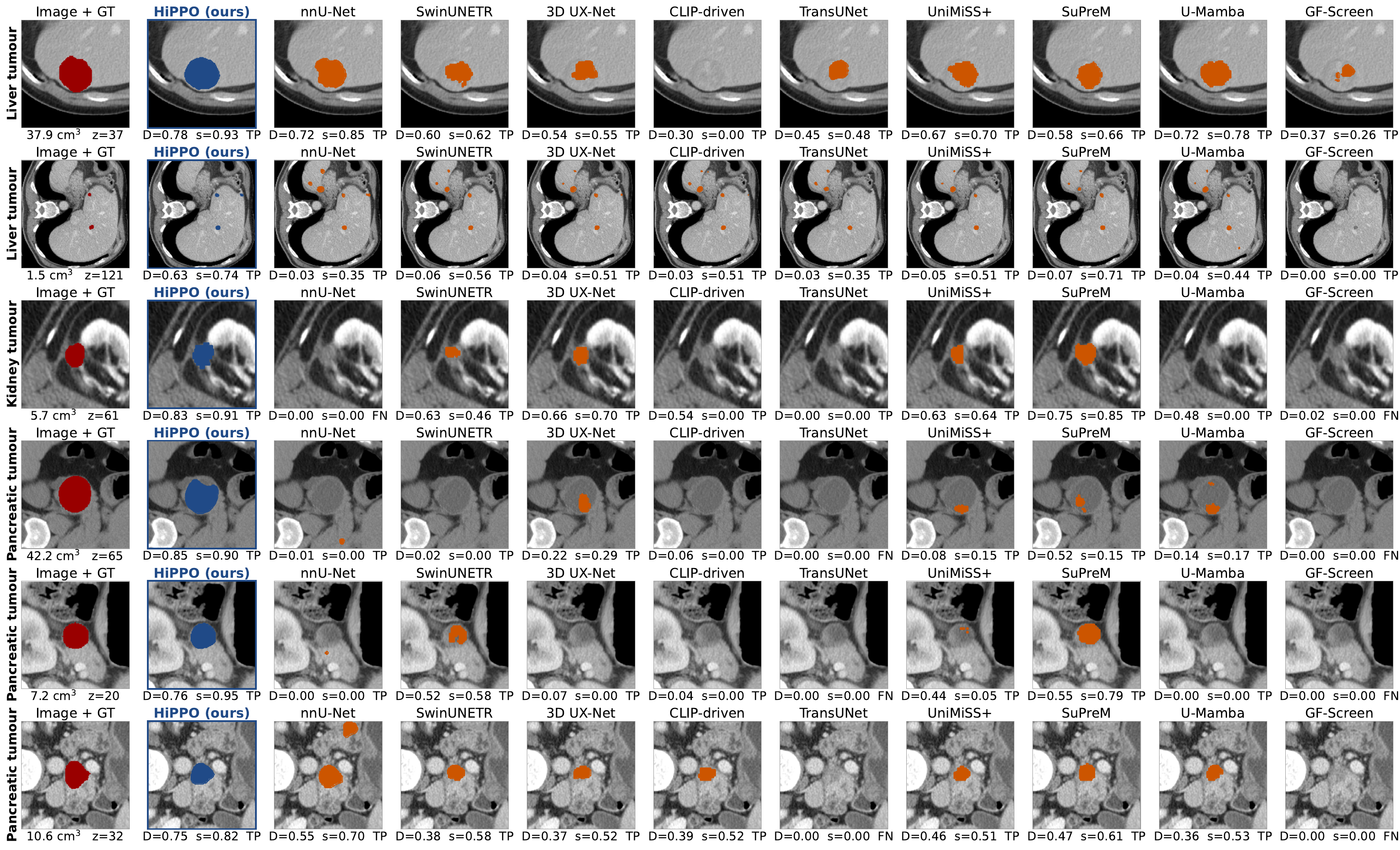}
    \caption{Qualitative lesion segmentation on the internal test set of MedBridge-CT.TumorExt. Each row is
    one case with a ground-truth (GT) lesion on the axial slice with the largest GT lesion area; 
    The first column overlays the GT as a solid dark-red mask on the CT; each model column
    shows only that model's own prediction, solid dark blue for \method\ and solid dark
    orange for a baseline; $D$ is the whole-volume 3D Dice, $s$ the Dice restricted to the displayed slice.}
    \label{fig:qual}
\end{figure*}

\paragraph{Visualization.} \method\ attains strong lesion segmentation performance on MedBridge-CT.TumorExt, and Fig.~\ref{fig:qual} provides several illustrative examples that juxtapose our predictions with those of the nine baselines, reporting both whole-volume and slice-level Dice for each method.

\paragraph{External performance across lesion sizes and operating regimes.}
Tab.~\ref{tab:external_size_sens} and Tab.~\ref{tab:external_roc95} show that
\method{} maintains a stronger sensitivity--specificity balance across
lesion sizes and operating regimes. At the transferred thresholds, it
achieves $85.11\%$ sensitivity with $84.21\%$ specificity on liver tumors,
$86.25\%$ with $94.86\%$ on kidney tumors and $63.98\%$ sensitivity with
$91.13\%$ specificity on pancreatic tumors,
while several baselines improve one metric only by sacrificing the other.
The advantage remains at clinically demanding ROC endpoints: at
$95\%$ specificity, \method{} reaches $73.24\%$ liver and $86.25\%$ kidney
sensitivity, compared with $35.21\%$ and $71.48\%$ for the strongest
baseline on each. At $95\%$ sensitivity, it retains
$61.65\%$ liver, $39.43\%$ kidney and $45.39\%$ pancreatic specificity,
whereas every baseline falls to zero on liver and kidney and the best
baseline reaches only $8.51\%$ on pancreas. Read at the $95\%$-specificity
point, its sensitivity for pancreatic lesions $\leq 2\,\mathrm{cm}$ is
$27.42\%$ against $14.52\%$ for the strongest baseline, and its liver
sensitivity for lesions $>2\,\mathrm{cm}$ is the highest in the cohort, so
the gain is not restricted to large, conspicuous lesions or to a single
favorable operating threshold.

 \begin{table*}[h]
        \centering
        \setlength{\tabcolsep}{4.2pt}       
        \renewcommand{\arraystretch}{0.94}   
        \fontsize{6.3}{7.7}\selectfont 
        \caption{Case-level sensitivity stratified by ground-truth lesion size, the organ-wide sensitivity, and specificity, on the OOD test set of MedBridge-CT.TumorExt.\{organ\}.}
        \label{tab:external_size_sens}

        \hspace*{-\tabcolsep}%
    \begin{tabular}{l cccc cccc cccc}
        \toprule
        \multirow{2}{*}{\textbf{Model}}
        & \multicolumn{4}{c}{\textbf{Liver Tumor (\%)}}
        & \multicolumn{2}{c}{\textbf{Kidney Tumor (\%)}}
        & \multicolumn{4}{c}{\textbf{Pancreas Tumor (\%)}}\\
        \cmidrule(lr){2-5}\cmidrule(lr){6-7}\cmidrule(lr){8-11}
        & \textbf{Se$_{\leq 2\,\mathrm{cm}}$} & \textbf{Se$_{> 2\,\mathrm{cm}}$} & \textbf{Se$_{\mathrm{all}}$} & \textbf{Spec}
        & \textbf{Se$_{\mathrm{all}}$}  & \textbf{Spec}
        & \textbf{Se$_{\leq 2\,\mathrm{cm}}$} & \textbf{Se$_{> 2\,\mathrm{cm}}$} & \textbf{Se$_{\mathrm{all}}$} & \textbf{Spec} \\
        \midrule
        nnU-Net~\citep{isensee2021nnu}
            & 31.25 & 50.52 & 49.90 & 84.96
             & 83.85 & 50.86
            & \textbf{95.16} & \textbf{95.16} & \textbf{95.16} & ~8.51 \\
        SwinUNETR~\citep{hatamizadeh2021swin}
            & 12.50 & 46.78 & 45.67 & 91.73
            & 76.29 & 86.29
            & 41.94 & 61.29 & 54.84 & 72.34 \\
        3D UX-Net~\citep{lee20223d}
            & \underline{37.50} & \underline{61.12} & \underline{60.36} & 87.97
            & 77.66 & 89.71
            & 35.48 & 58.87 & 51.08 & 81.74 \\
        CLIP-driven~\citep{liu2023clip}
            & 18.75 & 49.06 & 48.09 & 74.44
         & 84.54 & 52.57
            & \underline{56.45} & 55.65 & 55.91 & 48.23 \\
        TransUNet~\citep{chen2024transunet}
            & ~0.00 & 37.63 & 36.42 & \underline{94.74}
          & 63.92 & 89.71
            & ~8.06 & 20.97 & 16.67 & 93.09 \\
        UniMiSS+~\citep{xie2024unimiss+}
            & 31.25 & 56.76 & 55.94 & 89.47
          & \underline{84.88} & 92.00
            & 16.13 & 68.55 & 51.08 & 88.12 \\
        U-Mamba~\citep{ma2024u}
            & 12.50 & 35.34 & 34.61 & \underline{94.74}
       & 84.19 & 93.14
            & ~4.84 & 36.29 & 25.81 & \underline{96.63} \\
        SuPreM~\citep{li2024well}
            & \underline{37.50} & 57.17 & 56.54 & 88.72
          & 68.73 & 93.14
            & 37.10 & 62.90 & 54.30 & 77.84 \\
        GF-Screen~\citep{wu2026glance}
            & ~0.00 & 31.39 & 30.38 & \textbf{99.25}
       & 70.45 & \textbf{97.71}
            & ~4.84 & 26.61 & 19.35 & \textbf{99.29} \\
        \midrule
        \textbf{\method{} (ours)}
            & \underline{37.50} & \textbf{86.69} & \textbf{85.11} & 84.21
     & \textbf{86.25} & \underline{94.86}
            & 38.71 & \underline{76.61} & \underline{63.98} & 91.13 \\
        \bottomrule
        \end{tabular}
    \end{table*}

   \begin{table*}[t]
    \centering
    \setlength{\tabcolsep}{4.0pt}
    \renewcommand{\arraystretch}{0.94}
    \fontsize{6.3}{7.7}\selectfont

    \caption{
    Case-level operating characteristics read from the ROC curves on the
    OOD test cohorts of MedBridge-CT.TumorExt.\{organ\}: sensitivity at
    specificity $\geq 95\%$ and specificity at sensitivity $\geq 95\%$.
    Sensitivity is stratified by ground-truth lesion size for the liver
    and pancreas cohorts, where voxel-level masks are available; only
    overall sensitivity is reported for the kidney cohort.
    }
    \label{tab:external_roc95}

    \hspace*{-\tabcolsep}%
    \begin{tabular}{l cccc cc cccc}
        \toprule
        \multirow{3}{*}{\textbf{Model}}
        & \multicolumn{4}{c}{\textbf{Liver Tumor (\%) }}
        & \multicolumn{2}{c}{\textbf{Kidney Tumor (\%) }}
        & \multicolumn{4}{c}{\textbf{Pancreas Tumor (\%)}} \\
        \cmidrule(lr){2-5}
        \cmidrule(lr){6-7}
        \cmidrule(lr){8-11}

        & \multicolumn{3}{c}{\textbf{$\text{Se}_{@95}$}}
        & \multirow{2}{*}{\textbf{$\text{Sp}_{@95}$}}
        & \multirow{2}{*}{\textbf{$\text{Se}_{@95}$}}
        & \multirow{2}{*}{\textbf{$\text{Sp}_{@95}$}}
        & \multicolumn{3}{c}{\textbf{$\text{Se}_{@95}$}}
        & \multirow{2}{*}{\textbf{$\text{Sp}_{@95}$}} \\
        \cmidrule(lr){2-4}
        \cmidrule(lr){8-10}

        & \textbf{$\leq 2\,\mathrm{cm}$}
        & \textbf{$>2\,\mathrm{cm}$}
        & \textbf{All}
        &
        &
        &
        & \textbf{$\leq 2\,\mathrm{cm}$}
        & \textbf{$>2\,\mathrm{cm}$}
        & \textbf{All}
        & \\
        \midrule

        nnU-Net~\citep{isensee2021nnu}
        & 12.50 & 26.61 & 26.16 & 0.00
        & 23.02 & 0.00
        & 1.61 & 6.45 & 4.84 & \underline{8.51} \\

        SwinUNETR~\citep{hatamizadeh2021swin}
        & 6.25 & 31.81 & 30.99 & 0.00
        & 36.77 & 0.00
        & \underline{14.52} & 22.58 & 19.89 & 0.00 \\

        3D UX-Net~\citep{lee20223d}
        & \underline{25.00} & 34.51 & 34.21 & 0.00
        & 33.33 & 0.00
        & 9.68 & 25.81 & 20.43 & 0.00 \\

        CLIP-driven~\citep{liu2023clip}
        & 6.25 & 12.89 & 12.68 & 0.00
        & 32.99 & 0.00
        & 0.00$^{\dagger}$ & 0.00$^{\dagger}$
        & 0.00$^{\dagger}$ & 0.00 \\

        TransUNet~\citep{chen2024transunet}
        & 0.00 & \underline{36.38} & \underline{35.21} & 0.00
        & 53.26 & 0.00
        & 6.45 & 18.55 & 14.52 & 0.00 \\

        UniMiSS+~\citep{xie2024unimiss+}
        & 12.50 & 23.08 & 22.74 & 0.00
        & 49.83 & 0.00
        & \underline{14.52} & \underline{59.68}
        & \underline{44.62} & 0.00 \\

        U-Mamba~\citep{ma2024u}
        & 12.50 & 34.72 & 34.00 & 0.00
        & 60.14 & 0.00
        & 4.84 & 47.58 & \underline{33.33} & 0.00 \\

        SuPreM~\citep{li2024well}
        & \textbf{31.25} & 34.10 & 34.00 & 0.00
        & 60.82 & 0.00
        & 4.84 & 20.16 & 15.05 & 0.00 \\

        GF-Screen~\citep{wu2026glance}
        & 0.00 & 32.02 & 30.99 & 0.00
        & \underline{71.48} & 0.00
        & 4.84 & 27.42 & 19.89 & 0.00 \\

        \midrule
        \textbf{\method{} (ours)}
        & 6.25
        & \textbf{75.47}
        & \textbf{73.24}
        & \textbf{61.65}
        & \textbf{86.25}
        & \textbf{39.43}
        & \textbf{27.42}
        & \textbf{70.16}
        & \textbf{55.91}
        & \textbf{45.39} \\

        \bottomrule
    \end{tabular}
\end{table*}

\paragraph{Additional ablation studies.}
Tab.~\ref{tab:additional_ablation_macro} isolates the remaining design
choices under the same training schedule and supervision budget; every
variant differs from \method{} (full) in exactly one mechanism, so each row
measures how much that component contributes.
\textit{(a) Teacher aggregation.}
Mean aggregation outperforms soft-max aggregation at both temperatures, by
$1.56$, $1.82$, and $3.46$ points of AUC, BAcc, and F1 over soft-max at
$\tau=0.1$ (the gaps to $\tau=1.0$ are $1.73/1.62/4.10$), indicating that
retaining feedback from all applicable teachers is more effective than
concentrating the reward on the strongest response.
\textit{(b) Spatial alignment granularity.}
The sample-level row is the conventional alternative used in prior
feature-distillation work, not our mechanism. It mean-pools the student
bottleneck and each teacher's aligned target over all positions $p\in\Omega$ of
a crop into one vector each and matches the two pooled vectors with a single
cosine distance, so the teacher--student discrepancy collapses to one scalar per
crop and every position inside that crop receives identical supervision. The
three criteria of Eq.~\ref{eq:feat_loss} are still formed per position and then
averaged over $\Omega$, which keeps the weighting identical in composition and
makes granularity the only variable. Our position-wise matching instead resolves
the discrepancy at every bottleneck position $p$, and
improves AUC, BAcc, and F1 by $1.79$, $1.88$, and $1.24$ points over this
conventional alternative, the gain is attributable to our spatially
fine-grained alignment itself.
\textit{(c) Dynamic spatial weighting.}
The three criteria entering the position-wise maximum are complementary, and
each is necessary. Replacing the realized weight by a uniform one costs
$1.44/1.89/4.01$ points of AUC/BAcc/F1, and dropping any single criterion
degrades all three metrics: the boundary term $G_p$ by $1.43/1.66/2.85$,
the difficulty term $D_{k,p}$ by $1.71/1.51/2.07$, and the segmentation-error
term $\eta_p$ by $3.20/3.20/4.74$, the largest decline in the table. That
$\eta_p$ matters most although it is nonzero on only a thin sliver of
positions is expected: it upweights precisely the few positions where the
current segmentation contradicts the teachers, and those positions decide the
boundary and small-lesion pixels. No single criterion suffices and none is
dispensable.
Overall, the full configuration achieves the best result on every reported
macro metric, supporting the joint use of mean teacher aggregation,
position-wise distillation, and dynamic spatial weighting.

\begin{table}[h]
\centering
\footnotesize
\caption{
Additional mechanism ablations on the internal test set of \textit{MedBridge-CT.TumorExt}.
Results are macro averages over the three lesion classes.
Ablations reported in the main text are omitted.
Best results are shown in bold.
Panels (d)--(f) ablate the privileged semantic branch, the number of dense
slices, and the number of rollouts. The two shuffle variants are retrained with permuted soft tokens.
}
\label{tab:additional_ablation_macro}
\setlength{\tabcolsep}{4pt}
\renewcommand{\arraystretch}{0.97}

\begin{tabular*}{0.65\linewidth}{
    @{\extracolsep{\fill}} l ccc @{}
}
\toprule
\textbf{Variant}
& \textbf{AUC}
& \textbf{BAcc}
& \textbf{F1} \\
\midrule

\multicolumn{4}{l}{\textit{(a) Teacher aggregation}} \\
    Soft-max, $\tau=1.0$
    & 88.60 & 81.92 & 57.19 \\
   Soft-max, $\tau=5.0$
    & 88.90 & 81.91 & 58.24 \\
    Soft-max, $\tau=0.1$
    & 88.77 & 81.72 & 57.83 \\
    Soft-max, $\tau=0.5$
    & 85.14 & 77.80 & 54.04 \\

\midrule
\multicolumn{4}{l}{\textit{(b) Spatial alignment granularity}} \\
Sample-level distillation 
& 88.54 & 81.66 & 60.05 \\

\midrule
\multicolumn{4}{l}{\textit{(c) Dynamic spatial weighting}} \\
Uniform position weight
& 88.89 & 81.65 & 57.28 \\
w/o boundary term ($G_p$)
& 88.90 & 81.88 & 58.44 \\
w/o difficulty term ($D_{k,p}$)
& 88.62 & 82.03 & 59.22 \\
w/o error term ($\eta_p$)
& 87.13 & 80.34 & 56.55 \\

\midrule
\multicolumn{4}{l}{\textit{(d) Privileged semantic branch}} \\
Token-order shuffle
& 89.28 & 82.32 & 60.84 \\
Content--slot shuffle
& 88.57 & 81.98 & 58.61 \\
w/o privileged input
& 89.38 & 82.50 & 58.73 \\

\midrule
\multicolumn{4}{l}{\textit{(e) Number of dense slices ($32$ is full)}} \\
8 slices
& 89.32 & 82.61 & 60.05 \\
16 slices
& 89.42 & 82.90 & 61.16 \\
64 slices
& 86.38 & 78.92 & 54.75 \\

\midrule
\multicolumn{4}{l}{\textit{(f) Number of rollouts ($G{=}8$ is full)}} \\
$G{=}2$
& 88.62 & 81.36 & 56.19 \\
$G{=}16$
& 88.32 & 81.14 & 56.39 \\

\midrule
\textbf{\method{} (full)}
& \textbf{90.33}
& \textbf{83.54}
& \textbf{61.29} \\
\bottomrule
\end{tabular*}
\end{table}

    \begin{table*}[t]
        \centering
         \setlength{\tabcolsep}{2pt}           
    \renewcommand{\arraystretch}{0.94}    
    \fontsize{6.3}{7.7}\selectfont        
        \caption{Lesion-level detection on the internal test set of MedBridge-CT.TumorExt. Each of the three lesion classes is scored one-vs-rest. BAcc and F1 are reported at a fixed threshold of 0.5; the two ROC operating points are read directly off the curve without fixing a threshold.}
        \label{tab:oppoint_703}
        \resizebox{\textwidth}{!}{%
        \begin{tabular}{l cccc cccc cccc cccc}
        \toprule
        \multirow{2}{*}{\textbf{Model}}
        & \multicolumn{4}{c}{\textbf{Liver tumor (\%)}}
        & \multicolumn{4}{c}{\textbf{Kidney tumor (\%)}}
        & \multicolumn{4}{c}{\textbf{Pancreatic tumor (\%)}}
        & \multirow{2}{*}{\textbf{BAcc}$_{\textbf{ma}}$}
        & \multirow{2}{*}{\textbf{F1}$_{\textbf{ma}}$}
        & \multirow{2}{*}{${\text{Sp}_{@95}}_{\textbf{ma}}$}
        & \multirow{2}{*}{${\text{Se}_{@95}}_{\textbf{ma}}$} \\
        \cmidrule(lr){2-5}\cmidrule(lr){6-9}\cmidrule(lr){10-13}
         & \textbf{BAcc} & \textbf{F1} & $\text{Sp}_{@95}$ & $\text{Se}_{@95}$ & \textbf{BAcc} & \textbf{F1} & $\text{Sp}_{@95}$ & $\text{Se}_{@95}$ & \textbf{BAcc} & \textbf{F1} & $\text{Sp}_{@95}$ & $\text{Se}_{@95}$ & & & & \\
        \midrule
            nnU-Net~\citep{isensee2021nnu}
            & 59.61 & 28.99 & 39.50 & 26.72
            & 66.95 & 48.22 & ~0.00 & ~9.22
            & 51.16 & 21.63 & ~5.51 & ~4.55
            & 59.24 & 32.95 & 15.00 & 13.49 \\
            SwinUNETR~\citep{hatamizadeh2021swin}
            & 69.85 & 35.69 & 49.81 & 24.43
            & 73.68 & 54.91 & ~0.00 & 10.14
            & 61.75 & 26.32 & ~0.00 & 14.55
            & 68.43 & 38.97 & 16.60 & 16.37 \\
            3D UX-Net~\citep{lee20223d}
            & 69.66 & 35.54 & 43.52 & 23.66
            & 72.66 & 53.87 & ~0.00 & 13.36
            & 57.54 & 24.12 & ~0.00 & 20.91
            & 66.62 & 37.84 & 14.51 & 19.31 \\
            CLIP-driven~\citep{liu2023clip}
            & 65.32 & 32.39 & 43.27 & 29.01
            & 70.93 & 51.87 & ~0.00 & 13.82
            & 58.68 & 24.74 & ~0.00 & 20.00
            & 64.98 & 36.33 & 14.42 & 20.94 \\
            TransUNet~\citep{chen2024transunet}
            & 73.61 & 50.81 & ~0.00 & 40.46
            & 65.53 & 47.29 & ~0.00 & 33.18
            & 55.08 & 21.53 & ~0.00 & 8.18
            & 64.74 & 39.88 & ~0.00 & 27.27 \\
            UniMiSS+~\citep{xie2024unimiss+}
            & \textbf{83.16} & 53.48 & ~0.00 & 19.85
            & \underline{78.16} & 61.36 &~0.00 & 14.75
            & \underline{75.99} & \underline{46.11} & ~0.00 & \underline{43.64}
            & \underline{79.10} & \underline{53.65} & ~0.00 & 26.08 \\
            SuPreM~\citep{li2024well}
            & 75.76 & 41.32 & \underline{57.74} & 22.14
            & 77.13 & 59.77 & ~0.00 & 18.89
            & 68.29 & 30.89 & ~0.00 & 22.73
            & 73.73 & 43.99 & 19.25 & 21.25 \\
            U-Mamba~\citep{ma2024u}
            & 67.61 & 33.72 & 55.72 & 23.66
            & 74.19 & 55.44 & ~0.00 & 9.22
            & 56.61 & 23.70 & \underline{18.87} & 15.45
            & 66.14 & 37.62 & \underline{24.87} & 16.11 \\
            GF-Screen~\citep{wu2026glance}
            & 73.13 & \underline{54.26} & ~0.00 & \underline{45.80}
            & 74.83 & \underline{62.94} & ~0.00 & \underline{46.54}
            & 63.02 & 40.00 & ~0.00 & 27.27
            & 70.33 & 52.40 & ~0.00 & \underline{39.87} \\
        \midrule
           \textbf{\method (ours)}
            & \underline{81.62} & \textbf{61.06} & \textbf{72.96} & \textbf{51.91}
            & \textbf{78.36} & \textbf{68.14} & \textbf{57.69} & \textbf{58.53}
            & \textbf{78.97} & \textbf{63.30} & \textbf{48.77} & \textbf{62.73}
            & \textbf{79.65} & \textbf{64.17} & \textbf{59.81} & \textbf{57.72} \\
        \bottomrule
        \end{tabular}%
        }
    \end{table*}

\textbf{Strong performance at both the fixed threshold and clinically meaningful operating points.}
Tab.~\ref{tab:oppoint_703} reports the same \textit{MedBridge-CT.TumorExt} cohort at a fixed
threshold of $0.5$ together with two threshold-free ROC operating points, and every model is scored
from one and the same output rather than from whichever head suits it best, so the comparison is not
confounded by the choice of readout. At the fixed threshold, our model attains the best macro BAcc
($79.65$) and the best macro F1 ($64.17$), the latter exceeding the strongest baseline by $10.52$
points ($64.17$ vs.\ $53.65$). At the clinically meaningful operating points the advantage is even
more pronounced: we reach $\text{Sp}_{@95}=59.81$ against $24.87$ for the best baseline and
$\text{Se}_{@95}=57.72$ against $39.87$, and we are the only model whose $\text{Sp}_{@95}$ is nonzero
in all three organs ($72.96/57.69/48.77$). The zero entries of several baselines are not small
numbers but a structural failure: TransUNet, UniMiSS+ and GF-Screen sit at $0.00$ on macro
$\text{Sp}_{@95}$, meaning they reach $95\%$ sensitivity only by flagging every case, i.e.\ their
scores carry no usable information at that end of the curve. The model is therefore reliable both at
the default decision threshold and at the high-sensitivity / high-specificity operating points where
a screening decision is actually taken, which is precisely the property the presence head of
Sec.~\ref{sec:overview} is trained for.

\subsection{Summary: Feature-Space Changes from Distillation}\label{app:summary_distill}

\begin{figure*}[h]
    \centering
    \includegraphics[width=\textwidth]{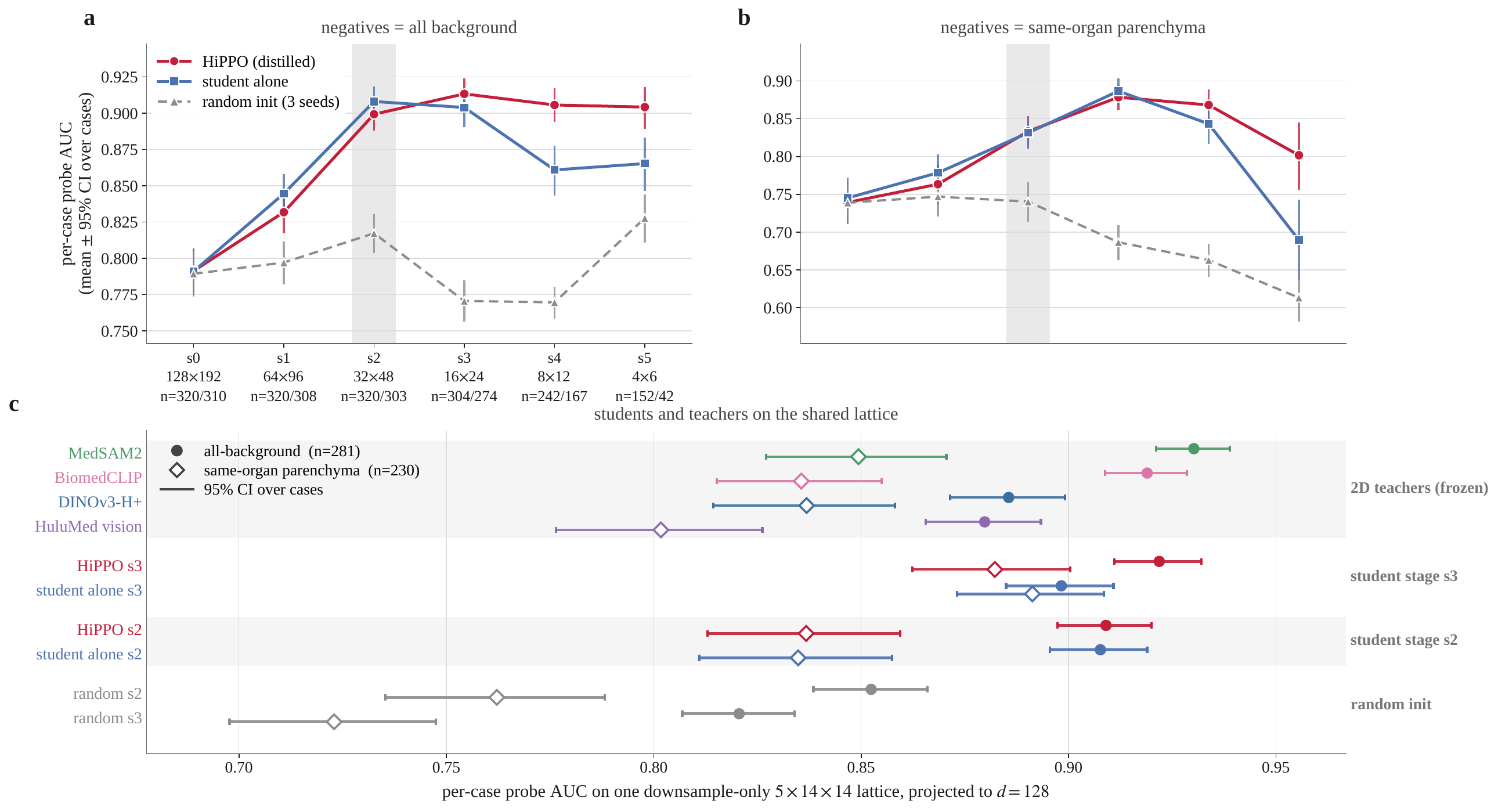}
    \caption{
Linear-probe lesion separability across the 3D encoder on the internal
test set of \textit{MedBridge-CT.TumorExt}.
\textbf{a,b.} Per-case AUC at stages s0--s5 for \method{}, the undistilled
student, and a random-initialized control, using all-background
(\textbf{a}) or same-organ (\textbf{b}) negatives. Markers and whiskers
denote means and 95\% bootstrap CIs; the gray band marks the pre-registered
endpoint s2.
\textbf{c.} Student stages and frozen 2D teachers evaluated on a common
lattice with the same $d=128$ linear readout. This probe uses a different
lattice and readout from Fig.~\ref{fig:sep_facets}, so absolute values should be
compared within stages; probe AUC measures linearly readable lesion evidence,
not segmentation performance.
}
    \label{fig:probe_depth}
\end{figure*}

\paragraph{Probe construction.}
We evaluate the six encoder stages \textit{s0}--\textit{s5}, ordered from fine to coarse. For
each case and stage, slice features are aggregated into a 3D grid whose cells
are labeled using ground-truth lesion coverage. The same cells are sampled
for every model, with negatives drawn either from all background or only from
healthy parenchyma of the target organ. Features are projected to $d=128$,
and an $L_2$-regularized logistic probe is evaluated using five-fold
case-level cross-validation. We report mean per-case AUC with 95\% bootstrap
intervals and use paired bootstrap tests with Holm--Bonferroni correction
over the twelve stage-by-negative-mode comparisons. The usable cohort
decreases at coarse stages because fewer cells satisfy the positive and
negative sampling requirements.

\paragraph{Distillation acts on the deeper stages.}
This depth-resolved probe is a separate experiment from the facet probe of
Fig.~\ref{fig:sep_facets}: it uses its own cell lattice and its own $d=128$
readout, so its absolute values are not interchangeable with the numbers reported
there, and comparisons are meaningful only between models within the same stage.
This depth profile is consistent with where the method injects its supervision: the
alignment targets are read at bottleneck resolution, so the transferred signal is
concentrated in the coarse stages rather than in the shallow, largely textural
ones, which are not the target of distillation. The distilled student pulls ahead
from \textit{s3} onward and the gap widens at \textit{s4} and \textit{s5}, where the
same-organ contrast shows the largest improvement; after Holm--Bonferroni
correction, the coarse-stage gains are significant. Distillation therefore reshapes
the deeper, lesion-relevant representations that the probe reads out. 

\paragraph{Relation to the frozen teachers.}
On the common lattice in Fig.~\ref{fig:probe_depth}\textbf{c}, every model is
scored by one shared readout, and the distilled student attains the highest
coarse-stage probe AUC of the three student arms, falling inside the range
spanned by the frozen teachers while the random-initialized control stays below
it. This supports the view that distillation makes deeper student features more
linearly aligned with the teachers' lesion-related representations.

\subsection{Summary: Separability and Multi-Expert Complementarity}
\label{app:summary_sep}
\label{app:summary_experts}

\begin{figure*}[!t]
  \centering
  \includegraphics[width=\textwidth]{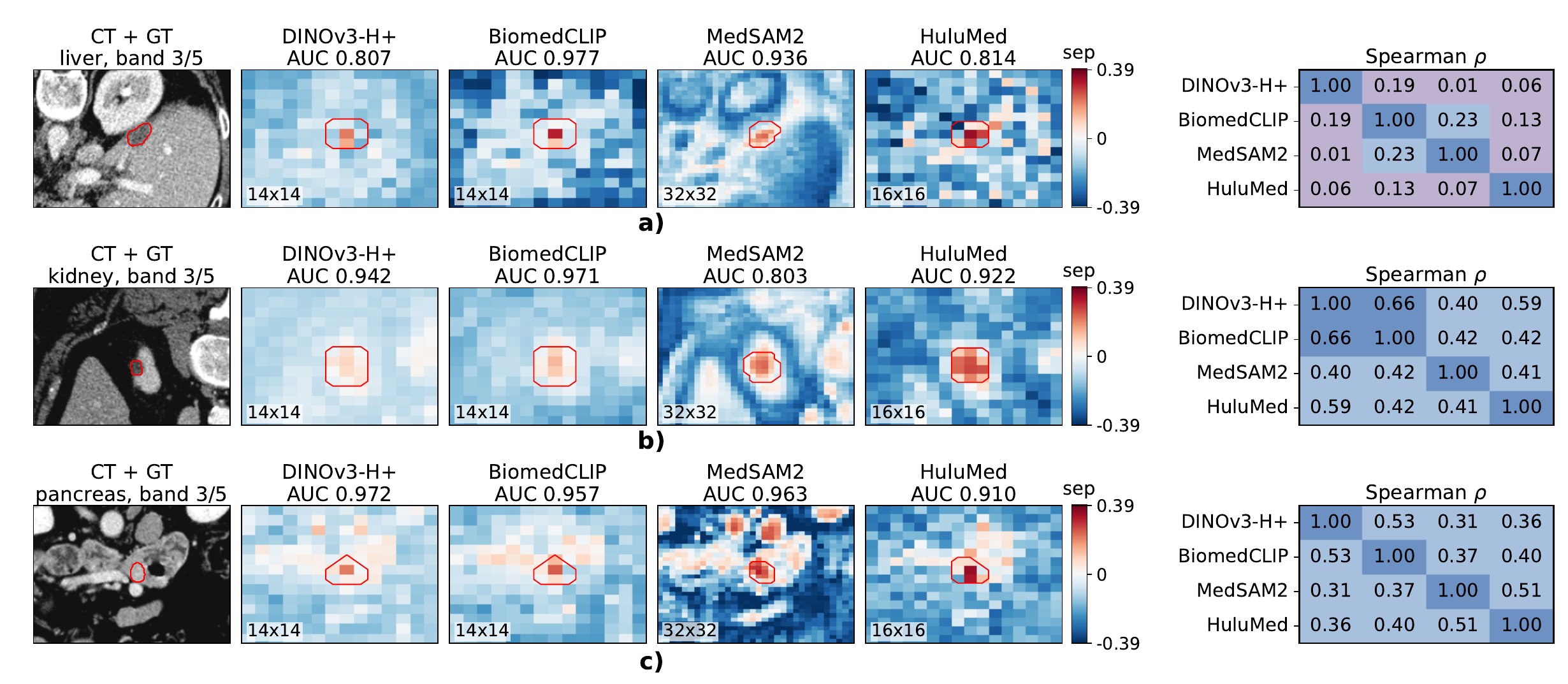}
  \caption{
  Frozen teachers provide strong but spatially distinct lesion evidence.
  Rows a--c show three sampled training cases, each with a lesion-centered
  CT slice, the ground-truth contour in red, and the corresponding
  teacher-specific patch-separability maps on a shared color scale.
  Map titles report per-case AUC, and the right column reports the
  cross-teacher Spearman correlation. Liver is selected as a low-agreement
  case with consistently high teacher AUCs; kidney and pancreas are selected
  near their median separability. Cohort-level analyses are provided in
  Fig.~\ref{fig:sep_facets}.
  }
  \label{fig:motivation}
\end{figure*}

The separability analyses first examine whether the frozen supervision
contains usable lesion-related information and whether that information is
redundant across teachers. On a randomly sampled subset of the training set,
we construct each teacher's patch-level separability map as
$\mathrm{sep}=\cos(f,c_{\mathrm{fg}})-\cos(f,c_{\mathrm{bg}})$, using the
case-specific lesion and background centroids; three such cases are displayed in
Fig.~\ref{fig:motivation}. The teachers achieve strong
lesion--background separation, but their spatial evidence overlaps only
partially: the mean off-diagonal Spearman correlation is $0.46$, with lower
agreement for pancreatic lesions despite their high separability. Performance
also decreases for smaller lesions and same-organ background, but remains
well above chance. The teachers therefore provide informative yet
non-redundant signals, motivating the pooled reward in
Eq.~\ref{eq:teacher_reward} and the position-wise emphasis on difficult
regions in Eq.~\ref{eq:difficulty}.

The shared probe further shows that this lesion-related signal remains
readable after distillation. In Fig.~\ref{fig:sep_facets}, \method{} attains the
highest probe AUC of the three student arms and lifts the student representation
further into the range spanned by the frozen teachers, whereas the
random-initialized control remains clearly below both trained models. The
depth-resolved probe of Fig.~\ref{fig:probe_depth}, described above, locates this
gain in the deeper encoder stages, where the method injects its supervision.
Together, the two probes
support transfer of the teachers' lesion-related structure without equating
linear separability with segmentation performance.

The downstream ablations in
Tab.~\ref{tab:ablation_mechanism_macro}(a) connect this representational
evidence to task performance. No single visual expert matches the complete
model, and removing any expert reduces macro AUC. DINOv3 illustrates the
interaction clearly: its single-expert configuration reaches an AUC of $88.57\%$,
yet removing it from the full pool still costs $2.41$ points, indicating that
its contribution depends on the other experts. Removing MedSAM2 reduces AUC
from $90.33\%$ to $87.61\%$, consistent with the importance of its
boundary-oriented features. Separately, removing the privileged VLM branch
reduces AUC and F1 by $1.56$ and $2.12$ points, respectively. Thus, the
visual teachers contribute complementary spatial representations, while the
VLM supplies an additional semantic signal outside the visual rollout reward.



     \begin{figure*}[!t]
      \centering
      \includegraphics[width=\textwidth]{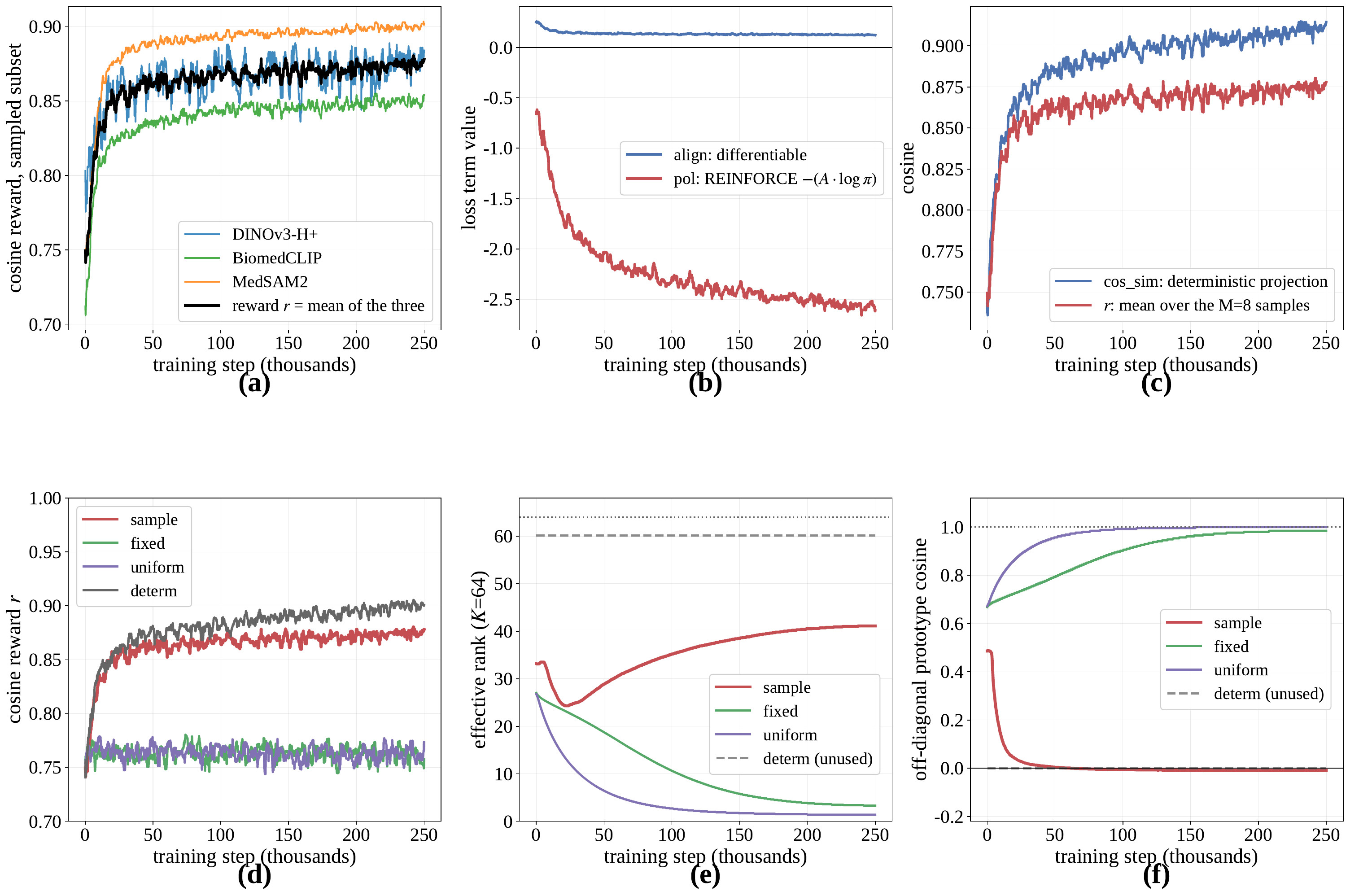}
      \caption{The OPD rollout policy as a policy gradient, measured over full training runs.
        \textbf{a)}~Reward: each frozen expert's cosine verdict on the prototype subset the
        student itself sampled, and their mean.
        \textbf{b)}~The two gradient channels: the differentiable alignment term, which
        updates the codebook and projector heads, and the codebook-GRPO term, whose
        score-function gradient flows through the student-conditioned policy, plotted as
        \emph{REINFORCE} in the legend.
        \textbf{c)}~The sampled reward tracks the baseline's deterministic cosine, i.e.\ one
        reward definition serving both consumers.
        \textbf{d--f)}~The same apparatus under four policy modes, matched on data, experts,
        $M{=}64$, $G{=}8$ and 250k steps; only policy mode differs. \textbf{d)}~cosine reward
        $r$; \textbf{e)}~codebook effective rank (dotted: $M$ isotropic); \textbf{f)}~mean
        off-diagonal prototype cosine ($+1$ = collapsed). Where the gate stops reading the
        position (\emph{fixed}, \emph{uniform}) the codebook collapses monotonically despite
        the entropy bonus, while \emph{sample} stays diverse; the dashed \emph{determ} curves
        in e,f) describe a bypassed, never-read tensor. All curves come from the training
        logs; these panels verify the mechanism and do not rank the modes.}
      \label{fig:policy_abc}
    \end{figure*}

\subsection{Summary: Policy-Based Learning}\label{app:summary_policy}

The rollout policy is measured twice: once as an optimization process, in
Fig.~\ref{fig:policy_abc}, and once by what degrading it costs on task
metrics, in Tab.~\ref{tab:ablation_mechanism_macro}b.

\textbf{One reward definition, two gradient channels.}
Fig.~\ref{fig:policy_abc}a shows the reward actually consumed: each frozen expert's cosine verdict
on the prototype subset the student itself sampled, together with their mean. Panel~(b) separates
the two paths that the reward takes. The differentiable alignment term reaches the codebook and the
projector heads but not the encoder, because the sampled composition is a detached hard selection
with no straight-through estimator. The codebook-GRPO term instead reaches the policy through a
score-function gradient on the student-conditioned selection. No gradient is routed through the
frozen experts. The encoder is updated by the dense and semantic distillation terms and by the
policy gradient via the policy (Tab.~\ref{tab:grad_paths}). Panel~(c) shows the sampled reward tracking the
deterministic cosine of the baseline over a full training run: the two consumers share one reward
definition, and moving to sampling changes how the measured subset is selected, not what is being
measured.

\textbf{Selection, not stochasticity, prevents codebook collapse.}
Fig.~\ref{fig:policy_abc}d--f isolates the failure mode the entropy bonus of Eq.~\ref{eq:policy_loss}
exists to prevent. Because the four runs share data, experts, codebook and rollout budget ($M{=}64$
entries, $G{=}8$ rollouts per unit) and
the 250k-step budget, the curves can differ only through how the gate reads the position. Where it
does not, \emph{fixed} and \emph{uniform}, the codebook's effective rank falls monotonically and
the mean off-diagonal prototype cosine climbs toward collapse even though the entropy term is active
throughout. The bonus slows degeneration but cannot prevent it once the selection carries no
position-specific information, because there is then no gradient that distinguishes one prototype
from another. Under \emph{sample} the codebook stays diverse, which is the mechanism claim of
Sec.~\ref{sec:rollout_policy} stated as a measurement rather than as an assertion. The dashed
\emph{determ} curves describe a tensor that is never read and are included only to show that its
geometry carries no information. These panels verify the mechanism; ranking the modes against each
other on task metrics is what panel~(b) of Tab.~\ref{tab:ablation_mechanism_macro} does.

On AUC and BAcc the four non-learned variants order as deterministic projection $>$
input-independent dropout $>$ soft mixture $>$ uniform random rollout, every one below the learned
policy. The
degenerate variants are ordered by how much of the student state they still condition on, not by how
much randomness they retain; had the gain been a stochastic regularization effect the ordering would
be reversed. Deleting the codebook-GRPO term costs 4.11 and 2.40 points of F1 and macro Dice. Removing weight unification
degrades AUC, BAcc, F1 and macro Dice by 1.51, 1.98, 2.04 and 2.07 points, which identifies the
shared difficulty weight, rather than sampling alone, as what couples the rollout to the baseline
distillation term.

\textbf{Choice of the number of codebooks.}
$R{=}2$ reaches 89.34\% AUC, 82.91\% BAcc and 61.92\% F1, and $R{=}3$ falls to 83.04\% AUC and 75.17\% BAcc,
so $R{=}1$ is the setting we report. The macro-Dice figures quoted in this
subsection ($52.41\%$ for the full model, $50.01\%$ without codebook-GRPO, $50.34\%$ without weight
unification) are measured on the same runs as
Tab.~\ref{tab:ablation_mechanism_macro}(a) but are not printed there, since that table reports the
classification metrics only.

\paragraph{Scope of the claim.}
Fig.~\ref{fig:policy_abc}d--f reports one run per mode and verifies the mechanism; it does not rank the
modes, which is what panel~(b) of Tab.~\ref{tab:ablation_mechanism_macro} does, on one benchmark.
The two are complementary evidence for the same claim rather than independent replications of it.
\subsection{Summary: Dynamic Spatial Weighting}\label{app:weight}

\begin{figure*}[!t]
    \centering
    \includegraphics[width=0.85\textwidth]{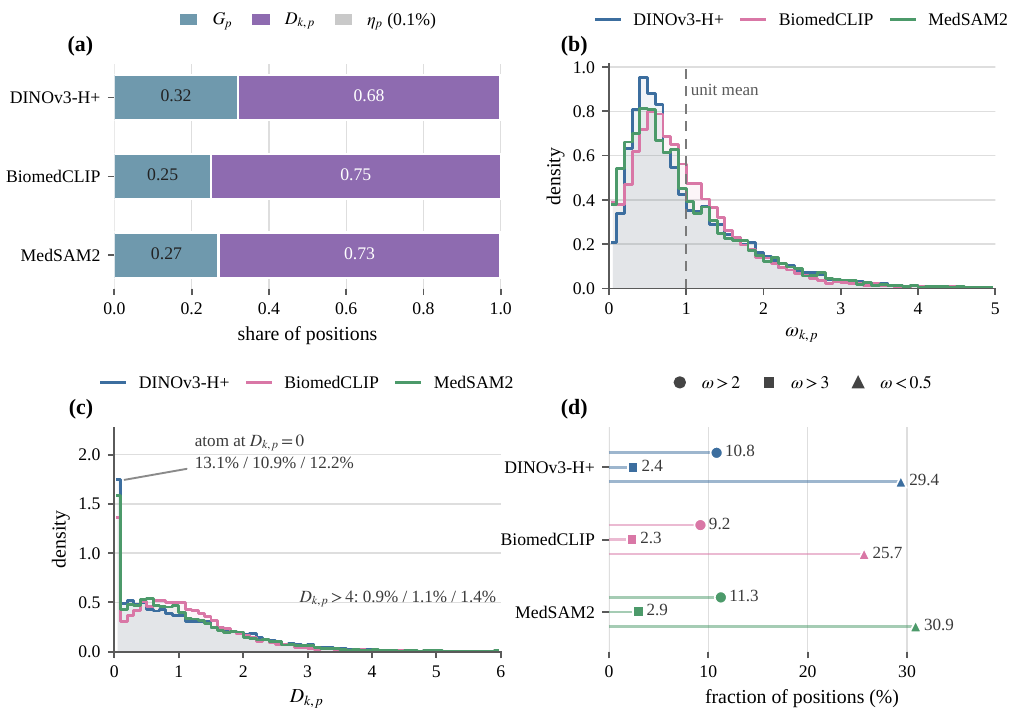}
    \caption{Statistics of the criteria and weights over 40 training batches.
    (a)~share of positions at which each criterion attains the maximum in $u_{k,p}$;
    (b)~per-teacher distributions of $\omega_{k,p}$; (c)~per-teacher distributions of
    $D_{k,p}$; (d)~tail fractions of $\omega_{k,p}$.}
    \label{fig:prio_stats}
\end{figure*}

\paragraph{Empirical behavior for dynamic weight.}
  Fig.~\ref{fig:prio_stats} evaluates the criteria and the realized weights by replaying the training loss of the checkpoint used for all main results on 40 training batches, i.e.\ 9{,}600 bottleneck positions per teacher. Two observations support the design. First, the arg-max shares realize the intended division of labor: $D_{k,p}$
    is the active criterion on roughly two thirds to three quarters of positions, $G_p$ on most of the remainder, and $\eta_p$ on a sliver too thin to resolve in the stacked bars. This hierarchy is what a nearly converged student predicts: rollouts still lag the teachers on most positions, in-plane edges keep a teacher-independent floor
   of emphasis even where the features have already aligned, and the error term fires only at isolated mistakes, which the max in Eq.~\ref{eq:feat_loss} lets override both salience and difficulty. 
   
   Second, the shape of the realized weight is the signature of the hinge,
    not of a rescaling: consistent with Eq.~\ref{eq:meanstd}, the $\omega_{k,p}$ histograms peak well below their unit mean and carry a long right tail, while the $D_{k,p}$ histograms open with an atom at zero, the positions the hinge releases, before a broad hump with a tail beyond four. The unit-mean constraint turns this into a budget: the roughly
   tenth of positions with $\omega_{k,p}>2$ is funded by down-weighting the aligned majority, so emphasis is transferred to a small hard subset rather than amplified uniformly.

\subsection{Summary: Privileged Semantic Token Matching}\label{app:summary_semantic}
The semantic branch matches teacher and student distributions on the teacher's
Top-$K_{\mathrm{tok}}$ support rather than the full vocabulary (Sec.~\ref{app:semantic_details}). As an
analysis of this design, we audited the reported checkpoint on 120 lesion crops, comprising 21{,}505
scored positions from teacher greedy rollouts, at $K_{\mathrm{tok}}=100$ over a vocabulary of
$V=151{,}936$. The teacher-selected support retains on average $99.91\%$ of the teacher's probability
mass (minimum crop-level mean $99.43\%$), so the discarded mass is negligible. Comparing the
restricted-support and full-vocabulary JSD on the same teacher and student distributions, the median
absolute difference is $6.0\times10^{-8}$ nats, $99.36\%$ of positions differ by less than $0.005$
nats, and the mean absolute difference is $2.65\times10^{-3}$ nats (about $0.38\%$ of $\log 2$).
Larger deviations are confined to a small tail, $0.56\%$ of positions with a difference of at least
$0.1$ nats, where the student places substantially less mass on the teacher support. The restriction
thus leaves the objective's value essentially unchanged at the vast majority of positions, while
making explicit that the term supervises agreement on the teacher-retained support rather than on the
full distribution.

\subsection{Training Cost}\label{app:cost}
As shown in Tab.~\ref{tab:train_cost}, under an identical nnU-Net configuration (same plan, batch size, schedule, and single GPU), \method requires approximately $1.96\times$ the per-epoch wall-clock time of the baseline nnU-Net, or 108.40\,h versus 55.44\,h in total. The difference comes from the additional forward and backward passes of the on-policy distillation and privileged-information modules, which are engaged only during training. At inference the student is the baseline nnU-Net itself, so the inference cost is unchanged.
\begin{table}[t]
        \centering
        \footnotesize
        \setlength{\tabcolsep}{6pt}
        \renewcommand{\arraystretch}{1.05}
        \caption{Training cost on \textit{MedBridge-CT.TumorExt}. Both runs share the same
        nnU-Net plan, batch size, schedule and a single GPU, so the difference is
        per-step compute only. Steady state excludes the first 20 epochs.}
        \label{tab:train_cost}
        \begin{tabular}{@{} l c c c @{}}
        \toprule
          & \textbf{nnU-Net} & \textbf{\method} & \textbf{Ratio} \\
        \midrule
        Mean epoch time                     & 199.6\,s & 390.2\,s & $1.955\times$ \\
        Steady-state epoch time ($n{=}980$) & 199.2\,s & 390.7\,s & $1.961\times$ \\
        Total wall clock                    & 55.44\,h & 108.40\,h & $+52.96$\,h \\
        \bottomrule
        \end{tabular}
    \end{table}
\section{Supplementary Method Details}\label{app:method_details}

\subsection{Student and Teacher Implementation}\label{app:student_teacher}

\paragraph{Student architecture.}
The shared encoder maps a 3D patch $x$ to
$f=E_\theta(x)\in\mathbb{R}^{C\times d\times h\times w}$ at the bottleneck resolution, and a dense
lesion decoder follows the encoder. Both the patch shape and the per-axis stride product are taken
from the nnU-Net~\citep{isensee2021nnu} plans of each dataset rather than fixed by us, so they are anisotropic and differ
across datasets, and the bottleneck grid $|\Omega_n|$ differs with them;
Tab.~\ref{tab:impl_details} lists the patch geometry selected for each benchmark. Where organ
annotations are available, we
use an organ-constrained variant that adds a second decoder for the organs: its logits are resized,
encoded, and injected into each lesion-decoder stage without detaching, so the two branches shape
each other, and an auxiliary organ segmentation loss is added to $\mathcal{L}_{\mathrm{dense}}$. A
multi-label presence head fuses lesion-decoder features across scales, applies adaptive max pooling,
and predicts per-class presence. $\epsilon$ denotes a small fixed numerical floor throughout.

\paragraph{Teacher implementation.}
The pool comprises three visual teachers, DINOv3-H+, BiomedCLIP, and MedSAM2, and one medical VLM, HuluMed-4B, which supplies the privileged semantic target detailed in App.~\ref{app:semantic_details}. DINOv3-H+ (the HugePlus variant, also written DINOv3-HugePlus in figure labels) and HuluMed-4B are the specific checkpoints used in every experiment; the text refers to them simply as DINOv3 and HuluMed. All teachers are frozen and their targets enter as detached tensors. Visual teacher features are recomputed on the fly at every step rather than precomputed, since the pseudo-RGB views depend on the sampled patch; no feature cache is used. For MedSAM2, we take features from the last stage of its Hiera image encoder and bypass the memory-attention module, so no prompt or temporal context is used. BiomedCLIP patch tokens are used as provided; because this teacher was trained with image-level contrastive supervision, its dense targets are weaker a priori, consistent with its behavior in our teacher-pool study.

\subsection{Visual-Feature Alignment}\label{app:feature_details}
\paragraph{2.5D-to-3D construction.}

Each input channel is rendered separately. For a chosen axial slice, we build a pseudo-RGB image from that slice and its two immediate neighbors; a multi-channel crop thus yields one such view per channel, and the per-channel teacher features are averaged at the end. The input has already been intensity-standardized by the dataset-level normalization of the nnU-Net plans, so no HU windowing is applied at this stage.

The mapping to $[0,1]$ depends on how the channel was standardized, since the two schemes place a lesion in very different parts of the intensity range. 
For a channel standardized with dataset-level statistics (wide spread, lesions near the mean), we clip the standardized values to a fixed symmetric window and map them affinely to $[0,1]$. 
For a channel standardized case-by-case, a fixed window would flatten the lesion. Instead, we stretch it from a low percentile of its own histogram to its maximum, clipping to $[0,1]$. Crucially, the three slices of a view share one window to preserve relative brightness. Each view is then normalized with a fixed channel mean and standard deviation, and bilinearly resized to the teacher's native input resolution.

Teacher $k$ yields a token grid of size $C_k\times H_k\times W_k$ per slice, where $H_k, W_k$ are determined by its native patch size. In-plane, we do not resample the grid: each bottleneck position takes the single token whose patch contains that position's center (nearest-neighbor correspondence). Along the axial axis, we spread several slices across the position's depth band, up to a fixed budget over the whole crop, and average their token features, matching a position against the slices it actually integrates. This produces $z_{k,p}\in\mathbb{R}^{C_k}$ at every $p\in\Omega$, where $\Omega$ indexes flattened batch and spatial positions. Because selecting one token per in-plane position and averaging across slices need not preserve the teacher's feature geometry, these aggregated targets serve as directional rather than metric references. The complete procedure is summarized in Algorithm~\ref{alg:25d_to_3d}.


\begin{algorithm}[t]
\caption{2.5D-to-3D Feature Construction for Teacher $k$}\label{alg:25d_to_3d}
\SetKwInOut{Input}{Input}\SetKwInOut{Output}{Output}
\Input{Standardized 3D crop $X \in \mathbb{R}^{C \times D \times H \times W}$, Teacher $k$ with native resolution $(H_k', W_k')$ and patch size defining grid $(H_k, W_k)$, depth budget $B$.}
\Output{Aggregated target features $z_{k,p} \in \mathbb{R}^{C_k}$ for all $p \in \Omega$.}
\BlankLine
\ForEach{channel $c \in \{1, \dots, C\}$}{
    \ForEach{axial slice $d \in \{1, \dots, D\}$}{
        Stack slices $d-1, d, d+1$ to form pseudo-RGB view $V_{c,d}$\;
        \eIf{standardized via dataset-level statistics}{
            Clip $V_{c,d}$ to fixed symmetric window and map affinely to $[0,1]$\;
        }{
            Compute low percentile $P_{low}$ and max $P_{max}$ of the view's histogram\;
            Stretch $V_{c,d}$ from $P_{low}$ to $P_{max}$ and clip to $[0,1]$ (shared across 3 slices)\;
        }
        Normalize with fixed channel mean/std and resize to $(H_k', W_k')$\;
        Extract teacher token grid $T_{c,d} \in \mathbb{R}^{C_k \times H_k \times W_k}$\;
    }
}
\BlankLine
\ForEach{spatial position $p \in \Omega$}{
    Find in-plane nearest-neighbor token index $(i_p, j_p)$ corresponding to $p$'s center\;
    Identify axial depth band $\mathcal{S}_p$ around $p$, bounded by budget $B$\;
    Average tokens across depth band: $z_{k,p} \leftarrow \frac{1}{|\mathcal{S}_p|} \sum_{d \in \mathcal{S}_p} T_{c,d}[:, i_p, j_p]$\;
}
\Return $\{z_{k,p}\}_{p \in \Omega}$ (used as directional references)\;
\end{algorithm}
\subsection{Spatial Prioritization}\label{app:spatialweight}

\paragraph{Segmentation-error details.}
In the segmentation-error criterion $\eta_p=\mathbf{1}\{\hat y_p\neq y_p\}$, $\hat y_p$ is
the student's arg-max class and $y_p$ is the training label, both reduced to the bottleneck
grid by nearest-neighbor interpolation. The criterion
is recomputed every step, so it tracks the student's current errors rather than a fixed
difficulty map, and it is detached like the other two criteria.

\paragraph{Moment interpretation of the difficulty criterion.}
To isolate the alignment-difficulty component, consider its linearized
form before the hinge and clipping and without the stabilizing
$\epsilon$:
\begin{equation}
D^{\mathrm{lin}}_{k,p}
=
t+
\frac{
\bar\delta_{k,p}-\mu_{\bar\delta_k}
}{
\sigma_{\bar\delta_k}
},
\label{eq:linearized_difficulty}
\end{equation}
where $\bar\delta_{k,p}=1-\bar q_{k,p}$ and
$\sigma_{\bar\delta_k}>0$. We temporarily exclude the maximum with the
other criteria. Let $\mu_{\delta_k}$ and $\sigma_{\delta_k}$ denote the
empirical mean and standard deviation of the deterministic matching
distance $\delta_{k,p}$ over $\Omega$. All empirical moments in this
derivation use normalization by $1/|\Omega|$. Since the standardized
term in Eq.~\ref{eq:linearized_difficulty} is centered,
\begin{equation}
\frac{1}{|\Omega|}
\sum_{p\in\Omega}
D^{\mathrm{lin}}_{k,p}
=
t.
\label{eq:linearized_difficulty_mean}
\end{equation}
The corresponding unit-mean-normalized criterion satisfies
\begin{equation}
\begin{aligned}
\frac{
\sum_{p\in\Omega}
D^{\mathrm{lin}}_{k,p}\delta_{k,p}
}{
\sum_{p\in\Omega}
D^{\mathrm{lin}}_{k,p}
}
&=
\mu_{\delta_k}
+
\frac{
\operatorname{Cov}_{p\in\Omega}
\bigl(\bar\delta_{k,p},\delta_{k,p}\bigr)
}{
t\,\sigma_{\bar\delta_k}
}
\\
&=
\mu_{\delta_k}
+
\frac{\rho_k}{t}\sigma_{\delta_k}.
\end{aligned}
\label{eq:meanstd}
\end{equation}
Here, the second equality holds when $\sigma_{\delta_k}>0$, and
$\rho_k$ is the empirical Pearson correlation between
$\bar\delta_{k,\cdot}$ and $\delta_{k,\cdot}$. If
$\sigma_{\delta_k}=0$, the covariance correction vanishes and the first
equality remains well-defined.

Eq.~\ref{eq:meanstd} makes the role of the rollout signal explicit.
Positive correlation between the rollout-derived and deterministic
distances raises the normalized criterion above the unweighted mean,
with an increment proportional to
$\rho_k\sigma_{\delta_k}/t$. When the two quantities are weakly
correlated, the additional emphasis correspondingly diminishes.

In the special case $\rho_k=1$, Eq.~\ref{eq:meanstd} reduces to
$\mu_{\delta_k}+\sigma_{\delta_k}/t$. For context, let
$\operatorname{CVaR}^{\mathrm{upper}}_{\alpha}$ denote the mean over the
worst $\alpha$ fraction of the empirical distance distribution. The
distribution-free moment bound is
\begin{equation}
\operatorname{CVaR}^{\mathrm{upper}}_{\alpha}[\delta_k]
\leq
\mu_{\delta_k}
+
\sigma_{\delta_k}
\sqrt{\frac{1-\alpha}{\alpha}}.
\label{eq:cvar_moment_bound}
\end{equation}
The standard-deviation coefficients in
Eqs.~\ref{eq:meanstd} and~\ref{eq:cvar_moment_bound} coincide when
\begin{equation}
\alpha
=
\frac{t^2}{1+t^2}.
\label{eq:tail_fraction}
\end{equation}
This links the scale parameter $t$ to a familiar tail-sensitive
coefficient when the rollout-derived and deterministic distances are
strongly aligned. The complete objective retains this motivation while
incorporating the bounded nonlinearities and additional weighting
signals described below.

In the deployed criterion, the hinge ensures non-negative weights and
suppresses positions whose rollout-derived distance is sufficiently
below the batch mean, while clipping limits the influence of outliers.
Because the resulting weights are detached, these operations
redistribute gradient magnitude across positions rather than introduce
a differentiable quadratic penalty. The deployed weight further
incorporates transition salience and segmentation error through the
maximum, followed by batchwise normalization.
Eq.~\ref{eq:meanstd} therefore characterizes the
alignment-difficulty component that motivates the complete
feature-distillation loss.

\paragraph{Interaction among criteria.}
The three criteria interact asymmetrically. With $t=1$ and a positive
clipping bound, $D_{k,p}>1$ exactly when the rollout-derived distance is
above its batch mean. At such positions, it necessarily dominates
$G_p,\eta_p\in[0,1]$. At positions with at-or-below-mean rollout
difficulty, $D_{k,p}\leq1$, allowing transition salience or segmentation
error to retain structurally important or currently misclassified
regions that would otherwise receive little alignment-based weight.
The maximum therefore prioritizes above-mean alignment difficulty while
preserving independent routes for spatial structure and task error.

Per-teacher standardization largely removes location and positive-scale
differences in each teacher's rollout-derived distances. It does not
make teacher contributions identical: after the hinge, clipping,
maximum, and batchwise normalization, the realized contribution of a
teacher is not determined solely by
$\mu_{\delta_k}+\rho_k\sigma_{\delta_k}/t$. Because the statistics and
normalizer are recomputed from the current batch, the weight assigned to
a position also adapts to the other positions in that batch.

\subsection{Privileged Semantic Branch}\label{app:semantic_details}

\paragraph{Privileged-view construction.}
We take the connected component of the lesion mask with the largest volume, treating components
below a few voxels as no lesion at all, and enlarge its bounding box by a fixed relative margin to
retain perilesional context. The cropping window is then clamped so that the achieved magnification,
taken as the geometric mean over the three axes, lies within a fixed range: the lower bound
keeps a small finding large enough to describe, the upper bound keeps enough surrounding tissue for
the teacher to localize it. The window is resampled trilinearly back to the original crop shape and
rendered into the same axial-slice stack the VLM receives on the unprivileged path, so the two
branches differ in magnification and annotation-based localization only, not in image format. The
teacher branch receives this view and no soft tokens; the student branch receives the slices of its
own crop together with its $N_s$ soft tokens. For lesion-free crops there is no component to
magnify, so the token term is skipped and only the readout term is applied, with an all-negative
target.

\paragraph{Token matching details.}
The teacher produces a greedy rollout of up to $T$ tokens, and the student branch is
scored on the same prefix. At each scored position both distributions are restricted to the
teacher's Top-$K_{\mathrm{tok}}$ tokens and renormalized over that set
before the divergence of Eq.~\ref{eq:sem_loss} is taken. This is a restriction rather than a
coarse-graining: no residual bin collects the discarded mass, so the term scores agreement on the
teacher's retained support and by itself carries no penalty for student mass placed outside it. The
support is the teacher's own, which is what keeps the term informative where the teacher is
confident. We use JSD rather than a
directed KL because it remains bounded when the student initially assigns near-zero mass to a
teacher-preferred token. Scoring the student on the teacher rollout places the
objective in the SeqKD~\citep{kim2016sequence} or ImitKD family~\citep{lin2020autoregressive}, rather than the
student-sampled family \citep{agarwal2024policy,gu2024minillm}.

\paragraph{Soft-token projection.}
$\Psi$ is a single linear map from the bottleneck width to the VLM hidden size followed by a layer
normalization, randomly initialized and trained from scratch with the student; it is not
warm-started from the VLM's own image projector. A learned per-slot embedding of the same dimension
is added to the $N_s$ tokens so that slots remain distinguishable to the frozen model beyond their
content.

\subsection{Optimization and Gradient Paths}\label{app:optimization_details}

Tab.~\ref{tab:grad_paths} enumerates which parameters each objective updates and
whether the gradient reaches the shared encoder under the hard Bernoulli sampling of
Eq.~\ref{eq:on_policy_sampling}.

\begin{table}[h]
\centering
\footnotesize
\caption{Gradient paths under the hard Bernoulli sampling in Eq.~\ref{eq:on_policy_sampling},
without a straight-through estimator. $E_\theta$: encoder; $\pi_\phi$: sampling policy;
$\mathcal{E}$: unified codebook; $h_k$: teacher-specific projectors; $\Psi$: soft-token projection.}
\label{tab:grad_paths}
\begin{tabular}{lccl}
\toprule
\textbf{Objective} & \textbf{Updates} & \textbf{Reaches $E_\theta$} & \textbf{Signal} \\
\midrule
$\mathcal{L}_{\mathrm{dense}}$ & $E_\theta$, decoders & yes & dense, differentiable \\
$\mathcal{L}_{\mathrm{cls}}$ & $E_\theta$, presence head & yes & view-level, differentiable \\
$\mathcal{L}_{\mathrm{policy}}$ & $\pi_\phi$, $\mathcal{E}$, $\{h_k\}$ & via $\pi_\phi$ & rollout, teacher-relative advantage \\
$\mathcal{L}_{\mathrm{feat}}$ & $E_\theta$, $\{h_k\}$ & yes & dense, priorities detached \\
$\mathcal{L}_{\mathrm{tok}},\mathcal{L}_{\mathrm{readout}}$ & $E_\theta$, $\Psi$ & yes & view-level, through frozen VLM \\
\bottomrule
\end{tabular}
\end{table}

Exactly one term in the objective is non-differentiable: the codebook-GRPO term of
Eq.~\ref{eq:policy_loss}, whose gradient is supplied by the score-function estimator. We use no
straight-through estimator and no continuous relaxation of the Bernoulli action. The alignment term
of the same equation therefore reaches only $\mathcal{E}$ and $\{h_k\}$, because the sampled
composition is formed from the codebook with a detached selection, and it is this term that
determines what the prototypes encode. Both $\mathcal{L}_{\mathrm{feat}}$ and the semantic
objectives are differentiable all the way to $E_\theta$: the former acts on the deterministic
representation $f$ through $\{h_k\}$, the latter on $f$ pooled into soft tokens through $\Psi$.

The semantic term is applied every $q$ steps to reduce training cost, and all trainable modules,
including $\Psi$, share one optimizer. The intermittent schedule is
therefore not exactly equivalent to applying $\alpha_{\mathrm{vl}}/q$ at every step: the two agree
in the long-run average gradient they deliver but differ in the within-window sequence the momentum
buffer accumulates. The method hyper-parameters are broadly consistent across benchmarks rather than
tuned per dataset, the clearest exception being $\lambda_{\mathrm{cls}}$, which weights the presence
head; that head is trained only where organ annotations exist and is switched off where they do not,
so $\lambda_{\mathrm{cls}}$ follows the dataset. The values we use are collected in
Tab.~\ref{tab:method_params}, and the per-benchmark geometry, batch and schedule in
Tab.~\ref{tab:impl_details}. $\alpha_{\mathrm{vl}}$ scales the semantic objective against the
segmentation losses present in that run; it is varied only in the mechanism ablations, where
setting it to zero is precisely how the semantic term is removed. The training
length is likewise set by the budget of each comparison rather than shared, so it differs between
the CT, MR and PET/CT settings.

\paragraph{The empty action.}
The action in Eq.~\ref{eq:on_policy_sampling} consists of $M$ independent
Bernoulli variables, and we intentionally allow the empty subset
$a_{i,u}\equiv 0$, which yields $\tilde f_{i,u}=0$. This case does not
require rejection sampling or special handling. Because each projector
$h_k$ is an affine transformation followed by layer normalization,
$h_k(0)$ is a fixed, finite teacher-specific output. Moreover,
$q_k$ in Eq.~\ref{eq:feat_distance} uses stabilized normalization, so
the resulting reward remains finite even in this case. The empty rollout
therefore participates in the same group-relative ranking as the other
$G-1$ candidates and is optimized by the same objective. We additionally
bound the pre-sigmoid logits and apply entropy regularization to keep the
Bernoulli policy away from numerically degenerate probabilities and to
discourage premature collapse. Importantly, the validity of the method
does not rely on the empty action having negligible probability; it is
simply one admissible codebook configuration handled by the general
formulation.
\section{Implementation Details}
\begin{table*}[h]
    \centering
    \setlength{\tabcolsep}{4pt}
       \renewcommand{\arraystretch}{0.97}
          \fontsize{6.3}{7.7}\selectfont 
    \caption{Per-benchmark training configuration of \method. Patch and spacing are
    $D{\times}H{\times}W$ as selected by the nnU-Net planner, except in
    \textit{MedBridge-CT.Nodule}~$^\dagger$, which trains on nodule-centered CT blocks of a fixed shape at
    their acquisition resolution. Rows marked~$^\ddagger$ run one epoch as a full pass over the
    training loader. Batch size is per GPU.}
    \label{tab:impl_details}
    \resizebox{\textwidth}{!}{%
    \begin{tabular}{@{} l l c c c c c c @{}}
    \toprule
    \textbf{Benchmark} & \textbf{Input} & \textbf{Patch} & \textbf{Spacing (mm)}
      & \textbf{Batch} & \textbf{Epochs\,${\times}$\,steps}
      & $\lambda_{\mathrm{cls}}$ & \textbf{GPUs} \\
    \midrule
    \textit{M.B.-CT.TumorExt} & CT              & $80{\times}128{\times}192$ & $2.50{\times}0.80{\times}0.81$ & 2 & $1000{\times}250$ & 0.5 & 1 \\
    \textit{M.B.-CT.TumorInt} & CT              & $96{\times}160{\times}160$ & $3.00{\times}1.00{\times}1.00$ & 2 & $1000{\times}250$ & 0.5 & 4 \\
    \textit{M.B.-CT.Nodule}   & CT blocks$^\dagger$ & $64{\times}128{\times}128$ & $2.00{\times}0.59{\times}0.59$ & 4 & $50^\ddagger$ & 1.0 & 4 \\
    \midrule
    \textit{M.B.-MR}          & DWI             & $80{\times}96{\times}80$   & $2.00{\times}2.00{\times}2.00$ & 2 & $1000{\times}250$ & 0.5 & 1 \\
    \midrule
    \textit{M.B.-PET/CT-Seg} & CT\,+\,PSMA & $112{\times}192{\times}112$ & $3.82{\times}3.27{\times}3.82$ & 2 & $1000{\times}250$ & 0.3 & 1 \\
    \textit{M.B.-PET/CT-Cls} & CT\,+\,FDG  & $112{\times}160{\times}128$ & $3.00{\times}2.04{\times}2.04$ & 2 & $1000{\times}250$ & 0.5 & 4 \\
    \bottomrule
    \end{tabular}%
    }
\end{table*}
All experiments are conducted on NVIDIA H20 GPUs (96\,GB). Our method and the nnU-Net-family
comparators inherit their configuration from nnU-Net's automatic planner for the dataset at hand:
patch size, target spacing, network depth and channel widths, intensity normalization statistics,
and the optimizer recipe of SGD, an initial learning rate of $10^{-2}$ under polynomial decay, deep
supervision and foreground oversampling. Training runs in bf16 automatic mixed precision, and the
three visual experts and the VLM are kept frozen throughout, so the trainable set is the student,
the codebook head and $\Psi$. The MONAI-based comparators keep their authors' defaults for architecture, loss, optimizer and augmentation. Their target spacing and patch size are also set per dataset, but only as far as each architecture allows: the crop has to be divisible by the encoder's window and patch sizes and the transformer-based comparators are tuned for near-isotropic crops, so their geometry stays close to the planner's choice without being equal to it. What is held fixed across frameworks is the schedule. Every method is trained for the same number of epochs, and \method is never given more crops per optimizer step than a comparator. Counted in samples seen, \method is therefore at or below every method it is compared with. Each comparator is thus evaluated under the configuration its own framework recommends.

Tab.~\ref{tab:impl_details} gives the per-benchmark configuration of \method. The five
settings that go through the nnU-Net pipeline share the budget above and differ only in what the
planner selects for each dataset, in $\lambda_{\mathrm{cls}}$, and in how many GPUs the global batch
is spread over. The batch size is the per-GPU value the trainer uses, which is 2 on every
single-GPU run irrespective of the batch the planner proposed.
The remaining method hyper-parameters are broadly the same across settings and are listed in
Tab.~\ref{tab:method_params}.
\textit{MedBridge-CT.Nodule} is the one
exception to the recipe above: it does not use planner-selected patches but nodule-centered CT blocks
at their acquisition resolution, and it is trained for 50 epochs, so one epoch is a full pass over the training loader.

\begin{table}[t]
    \begingroup
    \centering
    \footnotesize
    \setlength{\tabcolsep}{8pt}
    \renewcommand{\arraystretch}{1.06}
    \caption{Main hyper-parameters of \method, in three panels: objective weights, rollout and
    prioritization, and the privileged semantic branch. These values are broadly consistent across
    benchmarks rather than tuned per dataset; the per-benchmark geometry, batch, schedule and
    $\lambda_{\mathrm{cls}}$ are given in Tab.~\ref{tab:impl_details}. Optimizer, learning-rate
    schedule and precision follow the nnU-Net recipe described in the text.
    Each codebook entry is $e_m\in\mathbb{R}^{256}$.}
    \label{tab:method_params}
    \begin{tabular}{@{}ll@{\hspace{9pt}}ll@{\hspace{9pt}}ll@{}}
    \cmidrule(r){1-2}\cmidrule(lr){3-4}\cmidrule(l){5-6}
    \multicolumn{2}{@{}c}{\textbf{Objective weights}}
      & \multicolumn{2}{c}{\textbf{Rollout and prioritization}}
      & \multicolumn{2}{c@{}}{\textbf{Semantic branch}} \\
    \cmidrule(r){1-2}\cmidrule(lr){3-4}\cmidrule(l){5-6}
    $\lambda_{\mathrm{dis}}$ (distillation) & $0.5$
      & $M$ (codebook entries)       & $64$
      & $T$ (rollout length)         & $256$ tokens \\
    $\lambda_{\mathrm{policy}}$ (rollout term) & $0.5$
      & $G$ (rollouts per unit)      & $8$
      & $K_{\mathrm{tok}}$ (Top-$K_{\mathrm{tok}}$) & $100$ \\
    $\lambda_{\mathrm{sup}}$ (readout)      & $0.5$
      & $t$ (target agreement)       & $1$
      & $N_s$ (soft tokens)          & $8$ \\
    $\alpha_{\mathrm{vl}}$ (semantic term)  & $0.1$
      & $b$ (outlier bound)          & $5$
      & Magnification                & $[2{\times},4{\times}]$ \\
    $\beta$ (entropy bonus)                 & $0.01$
      & $q$ (semantic interval)      & $10$ steps
      &                              & \\
    $\lambda_{\mathrm{cls}}$ (presence)     & per benchmark
      & Slices per crop              & $32$
      & $R$ (codebooks)              & $1$ \\
    \cmidrule(r){1-2}\cmidrule(lr){3-4}\cmidrule(l){5-6}
    \end{tabular}
    \endgroup
\end{table}

\section{Limitations and Future Work}
\label{app:limitation}

Several limitations define the scope of the present study. The privileged
semantic branch requires lesion-centered views during training. Where
localization annotations are unavailable even in the training data, only the
visual-teacher pool remains applicable; quantifying performance in this
setting is left to future work. In addition, our experiments use one
particular combination of frozen teachers, although the framework can
accommodate other teacher pools through teacher-specific scoring functions.
The current evaluation is also restricted to 3D medical images, and its
applicability to 2D images and video has not yet been established.

Future work will explore larger and modality-specific teacher pools, expand
the smallest evaluation cohorts, and develop a unified, dimension-adaptive
framework for heterogeneous spatial and temporal representations. Such a
framework would extend the current 3D-specific formulation to broader medical
imaging modalities, including 2D images and video, while preserving shared
mechanisms for representation-level actions, teacher-specific feedback, and
privileged knowledge transfer.

\end{document}